\documentclass[lettersize,journal]{IEEEtran}
\usepackage{amsmath,amsfonts}
\usepackage{algorithm}
\usepackage{algpseudocode}
\usepackage{array}
\usepackage[caption=false,font=normalsize,labelfont=sf,textfont=sf]{subfig}
\usepackage{textcomp}
\usepackage{stfloats}
\usepackage{url}
\usepackage{xurl}
\usepackage{hyperref}
\usepackage{verbatim}
\usepackage{graphicx}
\usepackage{cite}
\usepackage{subcaption}

\usepackage{adjustbox}
\usepackage{makecell}

\usepackage{float}
\usepackage{amsthm}
\newtheorem{proposition}{Proposition}

\usepackage{booktabs}
\usepackage[table]{xcolor}
\usepackage{multirow}

\definecolor{bestred}{RGB}{220,50,47}
\definecolor{secondyellow}{RGB}{230,159,0}

\usepackage{threeparttable}
\definecolor{FBest}{RGB}{198,70,17} 
\definecolor{SBest}{RGB}{228,163,4} 
\definecolor{TBest}{RGB}{84,130,53} 

\newcommand{\best}[1]{\textcolor{bestred}{#1}}
\newcommand{\second}[1]{\textcolor{secondyellow}{#1}}

\newtheorem{assumption}{Assumption}
\newtheorem{definition}{Definition}

\DeclareMathOperator*{\argmax}{arg\,max}
\DeclareMathOperator*{\argmin}{arg\,min}

\begin{document}

\title{Distributional Bayesian Robust Financial Trading with Adversarial Synthetic Market Data}

\author{Simin Li, Ruixiao Xu, Zihao Mao, Zhiqian Liu, Haochong Xia, Zixin Ding, Pu Feng, Yuqing Ma, Yaodong Yang,  Qi Dou, Bo An, Hongyun Zhang\textsuperscript{\dag}, Xianglong Liu\textsuperscript{\dag}
\thanks{
S. Li, R. Xu, Z. Mao, Z. Liu, Y. Ma, and X. Liu are with the State Key Laboratory of Complex and Critical Software Environment (SKLCCDE), Beihang University, Beijing 100191, China.
P. Feng and X. Liu are also with Zhongguancun Laboratory, Beijing, China.
S. Li and Q. Dou are with the Chinese University of Hong Kong.
Zixin Ding is with the University of Chicago.
H. Xia and B. An are with Nanyang Technological University, Singapore.
Y. Yang is with the Institute for Artificial Intelligence, Peking University, Beijing 100871, China.
H. Zhang is with the Academy of Military Science, China.
\dag\ Corresponding authors: Hongyun Zhang, grandcloud88@163.com; Xianglong Liu, xlliu@buaa.edu.cn.
}
\thanks{This work was supported by National Natural Science Foundation of China (62606026) and Beijing Natural Science Foundations (305QYJH2026106003).}
}

\markboth{Journal of \LaTeX\ Class Files,~Vol.~14, No.~8, August~2021}%
{Shell \MakeLowercase{\textit{et al.}}: A Sample Article Using IEEEtran.cls for IEEE Journals}



\maketitle

\begin{abstract}
Standard algorithmic trading methods tend to overfit to training data and generalize poorly to volatile financial markets subject to macroeconomic shifts, such as changes in monetary policy, and external fluctuations driven by noise traders. We identify three core challenges: (1) building realistic and diverse market simulations for policy learning; (2) ensuring robustness to epistemic uncertainty in macroeconomic and regime changes; and (3) ensuring robustness to aleatoric external market fluctuations. We learn a distributional, Bayesian-robust trading policy from adversarially generated synthetic market data. We train a GAN-based generator conditioned on macroeconomic indicators to simulate realistic and diverse regime changes for policy learning. To handle regime uncertainty, we formulate trading as a Bayesian two-player zero-sum game. An adversary perturbs macroeconomic indicators to simulate worst-case markets, while the trader infers latent market regimes through Bayesian belief updates and acts robustly. We establish convergence to a robust Markov Perfect Bayesian Equilibrium (RMPBE) via Bayesian fictitious self-play. We model aleatoric market uncertainty with a distributional critic and prove that the distributional robust Bellman operator is a contraction. Based on the critic, we derive a mean-based trading rule for return-oriented trading and a CVaR-based rule for downside-risk-aware trading. Experiments on nine ETFs spanning commodities, foreign exchange, and equity indices show that the mean-based rule achieves higher annualized returns and Sharpe ratios, while the CVaR-based rule better controls maximum drawdown. During the COVID-19 pandemic, our method improves profitability and risk management.
Our code is publicly available at \url{https://github.com/lzqbuaaer/Bayesian-Robust-Financial-Trading-with-Adversarial-Synthetic-Market-Data}.

\end{abstract}

\section{Introduction}

\begin{figure}[!t]
    \centering
    \subfloat[Price-Volume Dependence]{%
        \includegraphics[width=0.46\linewidth]{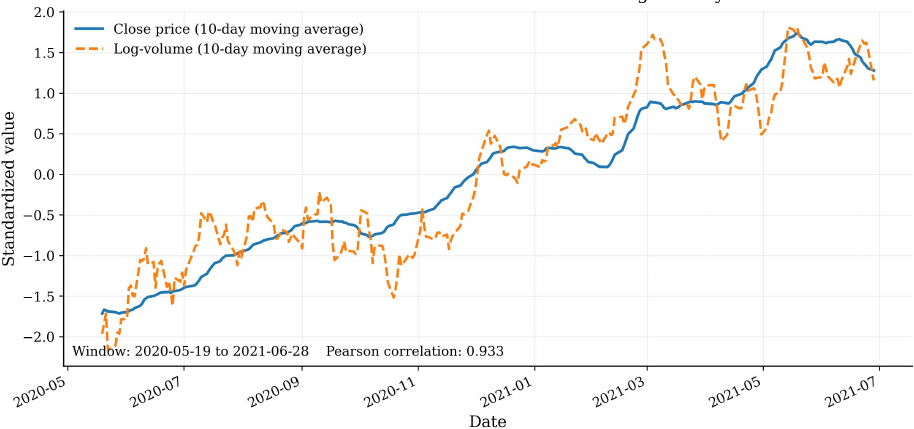}
        \label{fig:market_dependence}
    }
    \hfill
    \subfloat[Similar Histories, Divergent Futures]{%
        \includegraphics[width=0.46\linewidth]{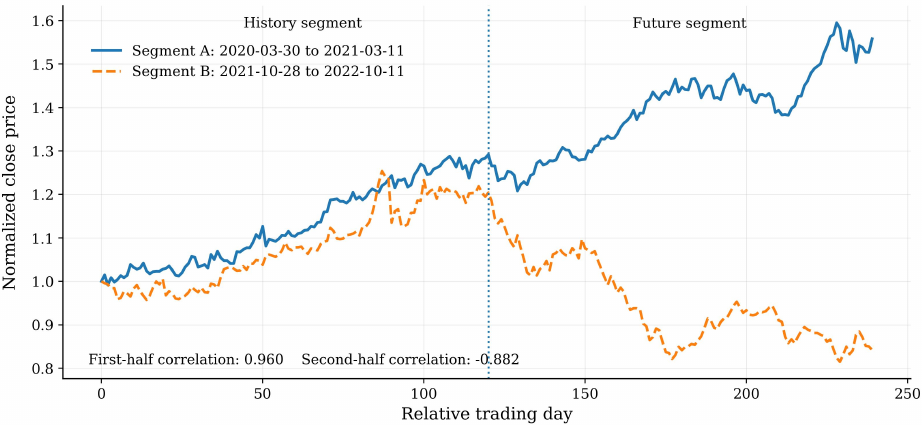}
        \label{fig:future_uncertainty}
    }
    \vspace{-0.08in}
    \caption{Illustration of market dependence and future outcome uncertainty in DBB.
    (a) Standardized close price and log-volume exhibit correlated dynamics, illustrating dependence across market variables.
    (b) Two segments with similar historical price dynamics subsequently evolve differently, illustrating uncertainty in future market outcomes.}
    \label{fig:market_motivation}
    \vspace{-0.12in}
\end{figure}

\IEEEPARstart{A}{lgorithmic} trading systems seek profit through automated trading decision making in financial markets. Recently, reinforcement learning (RL) has emerged as a promising paradigm for trading decision making, including systematic evaluation~\cite{sun2023prudex}, open trading platforms~\cite{sun2023trademaster,zhang2026finworld}, and specialized trading agents~\cite{zong2026archetypetrader,qin2026fineft}. However, financial markets exhibit complex dependencies among market variables and substantial uncertainty in future evolution. As illustrated in Fig.~\ref{fig:market_motivation}(a), the close price and trading activity exhibit strong co-movement, suggesting that market dynamics involve information beyond price observations alone. Fig.~\ref{fig:market_motivation}(b) further shows that two price segments with highly similar historical dynamics can subsequently evolve in substantially different directions, indicating that similar observed histories do not necessarily lead to similar future outcomes. These characteristics make it difficult for trading policies learned from historical data to generalize under changing market conditions.

These characteristics are particularly evident in Exchange-Traded Funds (ETFs) of commodities, foreign exchange (FX) pairs, and stock indices, where market dynamics are affected by two types of uncertainties. The first is epistemic uncertainty arising from the partial observability of the market. Market prices are influenced by macroeconomic fundamentals such as interest rates and inflation~\cite{mohammad2009impact,tang2012index,engel2016exchange}. In financial practice, authorities such as the Federal Reserve emphasize macro-driven stress testing; for example, the Dodd-Frank Act Stress Tests~\cite{FRB_DFAST_2024} require evaluating resilience under severe economic scenarios. However, macroeconomic indicators are released at relatively low frequencies and are subject to publication lags and subsequent revisions, leaving the contemporaneous macroeconomic state only partially observed by trading agents. The second is aleatoric uncertainty arising from irreducible randomness in market evolution. Heterogeneous market participants trade for idiosyncratic and non-fundamental reasons, including liquidity needs, portfolio rebalancing, and sentiment, producing noise-trader flows that perturb prices in ways that cannot be fully predicted~\cite{de1990noise,walters2023investor}.

Robust RL~\cite{nilim2005robustMDP3,iyengar2005robustMDP4} provides a principled framework for decision making under uncertainty by optimizing policies against adverse environment variations. However, existing robust RL approaches are not tailored to financial trading and leave three critical challenges insufficiently addressed: (1) constructing realistic and diverse market trajectories that preserve key market dependencies and incorporate macroeconomic conditions for policy learning; (2) optimizing trading decisions under partially observed and adversarial macroeconomic uncertainty; and (3) modeling aleatoric uncertainty in future returns to support flexible decisions under different risk preferences. To address these challenges, we develop a robust trading framework consisting of a macro-conditioned market generator, a belief-conditioned Bayesian robust trading policy, and a distributional decision-making module.

In this paper, we propose a robust trading algorithm against financial uncertainties. Our framework includes a data simulator for policy learning, a policy that infers hidden market regimes to make robust decisions, and a distributional decision making framework that accounts for inherent market uncertainties. Technically, to generate realistic and diverse adversarial market conditions for policy learning, we propose a hybrid generator conditioned on macroeconomic data based on a Generative Adversarial Network (GAN) \cite{goodfellow2020generative} to capture the complex market dynamics. The generator captures financial structure by consider temporal, inter-instrument, inter-feature, and feature–macro correlations in the market. By conditioning on macroeconomic indicators, our model learns from historical data while systematically injecting macro-driven variations, enabling the synthesis of realistic market scenarios covering diverse adverse regimes that go beyond history.

To make robust decisions under macroeconomic uncertainty, we model the problem as a two-agent, zero-sum Bayesian Markov game. An adversarial agent controls the macroeconomic indicators in our data generator, mimicking the worst-case deviation from historical norms to induce stressed market conditions. Rather than modeling the high-dimensional macroeconomic factor directly, the trading agent infers a belief over a low-dimensional market regime using a quantile belief network. The regime captures the prevailing statistical state of the market, such as bull or bear conditions, and serves as a decision-relevant summary that evolves relatively slowly and can be inferred directly from market observables. Next, the trader maximize profit under this belief, forming a Robust Markov Perfect Bayesian Equilibrium (RMPBE). We proof the existence of RMPBE and shows it weakly dominates non-Bayesian solution. To achieve RMPBE, we propose Bayesian neural fictitious self-play (NFSP) and prove its convergence in tabular case. The worst-case return serves as an empirical lower bound, guaranteeing that the agent's return exceeds this threshold whenever the perturbation is less than worst-case.

To model the inherent market uncertainties, we change the value function from predicting a single expectation-based value to a value distribution, corresponding to advances in distributional RL \cite{bellemare2017distributional}. Conditioned on Bayesian belief over the macroeconomic condition, the process better models diverse future trend distributions under varying macro indicators. Considering worst-case market, the distributional value function is updated through a distributional robust Bellman operator, which we prove it converge under a $\sqrt{\gamma}$ contraction. The distributional nature of the value function naturally accommodates flexible decision criteria. To maximize expected profit, we adopt a risk-neutral rule that selects actions according to the mean of the return distribution; for risk-sensitive trading, we instead adopt a Conditional Value-at-Risk (CVaR) rule that targets the adverse tail of the distribution to limit downside losses.

Experiments conducted on nine ETFs covering commodities, foreign exchange, and equity indices shows our method achieves better return and risk control comparing with 12 baselines. Moreover, our method enables flexible decision rules: mean-based rule achieves higher annual return rate and Sharpe ratio, whereas the CVaR-based decision rule yields better maximum drawdown control. In extreme events such as the COVID-19 pandemic, our distributional critic models market uncertainties and supports meaningful and interpretable decision making, providing a feasible solution for trading in volatile financial markets.



This paper is an expansion of a previous conference paper \cite{xia2026bayesian}, in which we have added new work on trading flexibility, theoretical completeness and empirical performance.  Specifically, we (1) include distributional RL to model and improve the robustness against aleatoric market volatility, adding support  to flexible trading rules to maximize return or minimize drawdown. (2) Provided a formal framework of robust trading and related theoretical guarantees, including the existence of game-theoretic solution and its weak dominance over existing solutions, contraction of distributional value function update and convergence of overall framework. (3) Improved the trading result on nine ETFs and show better profit and drawdown control.

\section{Related Work}

\subsection{Reinforcement Learning for Financial Trading}

As a sequential decision-making problem, reinforcement learning has recently gained substantial interest in financial trading. To evaluate the trading algorithm, PRUDEX-Compass measure algorithms by its profitability, risk control, reliability, diversity, and explainability \cite{sun2023prudex}. Financial platforms include TradeMaster \cite{sun2023trademaster} and FinWorld \cite{zhang2026finworld}, providing standardized implementation and benchmarks for trading. In algorithm side, EarnHFT proposed an efficient hierarchical RL framework for high-frequency trading \cite{qin2024earnhft}, while MacroHFT incorporated memory augmentation and context-aware policy aggregation for minute-level trading \cite{zong2024macrohft}. DeepClair used market forecasts to support portfolio selection \cite{choi2024deepclair}, and AlphaGAT combined alpha-factor learning with graph attention for adaptive portfolio selection \cite{li2025alphagat}. For future trading, FineFT use ensemble RL to enable risk-aware high-frequency trading with high leverage. Our work differs from these methods in two respects. First, we explicitly target robustness, providing a reliable trading policy even under worst-case market uncertainty. Second, we focus on medium-frequency trading, whose dynamics are governed by macroeconomic fundamentals, which differs from high-frequency trading that focus on market-microstructure, and from long-horizon investment where focus on slow-moving factor and valuation premia prevail.

\subsection{Robust Reinforcement Learning}
Our research falls broadly into the field of robust reinforcement learning, which is theoretically grounded in the robust Markov Decision Process (MDP) framework \cite{nilim2005robustMDP3, iyengar2005robustMDP4, tamar2013robustMDP6, wiesemann2013robustMDP5}. In a robust MDP, the agent (defender) is trained to be resilient against an adversary that selects worst-case scenarios within an uncertainty set. These uncertainties can arise in environment transitions \cite{pinto2017rarl, mankowitz2019robustMDP1}, actions \cite{tessler2019actionrobustmannor}, states \cite{zhang2020samdp, zhang2021atla}, or rewards \cite{wang2020robustreward}. Beyond this general framework, our method is related to action-based adversarial policy learning \cite{gleave2019iclr2020advpolicy, guo2021icml2021}, which shows that RL agents can be exploited by adversaries executing learned worst-case policies, and system identification \cite{xie2022robust}, which infers latent variables to support better state-conditioned decisions. Our work extend these directions by introducing dynamic, time-varying perturbations to the financial environment, enabling the trading agent to identify and adapt to such attacks for improved performance. Finally, we provide a formal Bayesian-game formulation \cite{harsanyi1967games} that models macroeconomic indicators as hidden, incomplete information, supporting theoretical analysis and rigorous performance guarantees.

\subsection{Financial Time-Series Generation and Market Simulation}

A challenge in algorithmic trading is to provide high-quality and diverse market data. Traditional agent-based methods simulate market participants to replicate the data stream \cite{axtell2022agent} or integrate stochastic effects \cite{shi2023neural}, are often constrained by assumptions about agent behaviors and empirical models, raising doubts about their capacity to capture real-world complexity \cite{vyetrenko2020get}. In contrast, deep generative models provide a data-driven alternative, learning temporal and cross-sectional dependencies directly from data. Generative Adversarial Networks (GANs) have emerged as a popular framework in this domain \cite{goodfellow2020generative, li2015generative}. TimeGAN \cite{yoon2019time} combines autoencoder-based representations with adversarial training, with domain-specific follow-ups \cite{yu2019cwgan,esteban2017real,he2022novel}. In the financial realm, FIN-GAN \cite{takahashi2019modeling} employs a vanilla GAN architecture to synthesize price features. In our paper, we condition generative models on macroeconomic factors to simulate diverse market regimes not fully observed in historical datasets, offering a strong stress-testing scenario for robust trading.

\subsection{Distributional Reinforcement Learning}

Financial markets are inherently full of uncertainties. Distributional RL provides a principled way to model such randomness by changing value function to model the full return distribution instead of only its expectation. C51 \cite{bellemare2017distributional} first proposed to model value distribution in a categorical way. Later work develop quantile-regression-based distributional RL and implicit quantile networks, improving the flexibility of return-distribution representation and shows the feasibility of distributional RL of performing flexible decisions \cite{dabney2018distributional,dabney2018implicit}. Later works studied distributional RL from a theoretical angle. For risk-sensitive policies, researchers have established convergence and regret bounds \cite{xiao2024policy, chen2024provable, liang2024bridging}; for robust distributional RL, convergence guarantees have likewise been derived \cite{liu2022distributionally,lu2024distributionally,singh2020improving}. Different from a purely theoretic perspective, our work leverage distributional RL to build a flexible trading framework that performs well empirically under unknown macroeconomic conditions, while also establishing, on the theoretical side, convergence of the value function under a belief over worst-case macroeconomic uncertainty.

\section{Problem Formulation}

In this section, we first define a market generator conditioned on macroeconomic factor, then formulate robust financial trading as a two-player zero-sum Bayesian Markov game, with the market as transition functions, and define the capability of attacker and robust trading agents. Finally, we give solution concept as a robust Markov perfect Bayesian Equilibrium and discuss its theoretical properties.

\subsection{Macro-Conditioned Financial Market}

Consider a financial market comprising multiple instruments, each described by multiple features. At time $t$, let $x_t \in \mathcal X$ denote the market observation, which collects the feature values of all instruments. We define the target segment of length $L$ ending at time $t$ as $X_t = X_{[t-L+1:t]} = [x_{t-L+1}, \ldots, x_t]$, and the immediately preceding historical segment of equal length as $X_{t-L} = X_{[t-2L+1:t-L]}$. The associated macroeconomic context is $M_t \in \mathcal M = [m_{t-2L+1}, \ldots, m_t] \in \mathcal M$ of length $2L$, where $m_t$ is the macroeconomic factor at time $t$. Our aim is to learn the conditional distribution:
\begin{equation*}
\mathcal{T}(X_t\mid X_{t-L},M_t) = p(X_t\mid X_{t-L},M_t),
\end{equation*}
which models the evolution of the market conditioned on past observations and prevailing macroeconomic conditions.

\subsection{Robust Trading Formulation}

We define the robust trading problem as a two-player zero-sum Bayesian Markov game:
\begin{equation*}
\mathcal{G}=\langle \mathcal{S}, \mathcal{A}, \mathcal M, \Theta, \mathcal{T}, \mathcal{R}, \gamma \rangle,
\end{equation*}
where $\mathcal{S}$ is the trading state space containing extracted trading features, $\mathcal{A}$ is the trading action space containing three actions, namely long position, short position and close position\cite{deng2016deep}. $\mathcal M$ is the space of macroeconomic indicator of length $2L$, $\Theta$ is a categorical space indicating market regimes, $\mathcal{T}: \mathcal S  \times \mathcal M \rightarrow \Delta(\mathcal S)$ is the transition kernel, $\mathcal{R}: \mathcal S \times \mathcal A \rightarrow \mathbb R$ is the reward function, and $\gamma \in [0,1)$ is the discount factor.

In conventional trading setting, at time $t$, the market generator $\mathcal T$ generates trading data $X_t$ using previous market data $X_{t-L}$ and macroeconomic factor $M_t$. The trading state is defined as $s_t=[f(X_t),x_t,a_{t-1}]$, where $f(\cdot)$ is the operator that extracts technical indicators from the recent market segment, and $a_{t-1}$ is the previous action taken. The agent next selects action according to $\pi(a_t|s_t)$ and receives reward $r_t$. Note that the transition is independent of actions because individual trades exert negligible influence on the market \cite{barber2008retail}. In the robust trading game, we model the uncertainty in published macroeconomic data as an attacker, which arise from low-frequency updates and release lags. The robust trading agent must maximize its profit under worst-case attacks.

\textbf{Attacker's capability.} We model uncertainty in the published macroeconomic data as an adversarial perturbation $M_t^{\mathrm{adv}} \in \mathcal{M}$, which yields corrupted macroeconomic data $\tilde{M}_t = M_t + \epsilon M_t^{\mathrm{adv}}$, where $\epsilon$ denotes the uncertainty magnitude. The corrupted factor $\tilde{M}_t$ affects the agent's observation via market transition $\mathcal{T}(X_{t} \mid X_{t-L}, \tilde{M}_t)$. The attacker selects the perturbation through an adversarial policy $\pi_{\mathrm{adv}}(M_t^{\mathrm{adv}} \mid s_t)$ so as to minimize the trader's profit. The adversary is active only during training, where it emulates macroeconomic uncertainty; the robustness it induces is intended to transfer to the uncertainty that arises naturally in the market at test time.

\textbf{Defender's capability.} The robust trader acts as the defender and observes only the current state $s_t$, without assess to the perturbed macroeconomic data $\tilde{M}_t$. To make robust decisions, the defender first infers current market regime $\theta \in \Theta$, forming a belief $b_t = p(\theta_t|s_t)$, and then selects actions conditioned on this belief through the policy $\pi(a_t|s_t, b_t)$. The defender's goal is to learn a robust policy that remains profitable even under worst-case attackers. At test time, the adversary is removed and the trader operates under market data without perturbation. To handle market variations in real world, the trader needs to infer the latent market regimes to make robust decisions.

\subsection{Solution Concept}

We now define the solution of the game. To make optimal decisions, a robust trader must infer the hidden macroeconomic data, forming belief $b_t = p(\theta_t|s_t)$, and make robust decisions conditioned on this belief. Define the distributional return $Z^{\pi, \pi_{adv}}(s, a, b)$ as the sum of discounted reward of the agent's trajectory, the value function $V^{\pi, \pi_{adv}}(s, b)$ is the expected return from taking policy $\pi$ and $\pi_{adv}$ from state $s$:
\begin{equation*}
V^{\pi, \pi_{\mathrm{adv}}}(s, b) = \mathbb E \left[Z^{\pi, \pi_{\mathrm{adv}}}(s, a, b)\right] = \mathbb E_{\pi, \pi_{\mathrm{adv}}} \left[ \sum_{t=0}^\infty  \gamma^t r_t\right].
\end{equation*}
Assume belief and policy are updated under the condition of Bayesian games \cite{shoham2008bayesiangame1}: (1) \emph{Consistency}. At each timestep $t$, the trader's belief is the posterior over the latent regime given the current state, $b_t = p(\theta_t|s_t)$, where the posterior is taken under the macro-conditioned generative model. (2) \emph{Sequential rationality}. Each policy maximizes the expected value function under belief $b$, the solution concept is an equilibrium between adversary and trading policy:
\begin{definition}[Robust Markov Perfect Bayesian Equilibrium]
\emph{Under assumption of consistency and sequential rationality, the adversary \(\pi_{\mathrm{adv}}\) and robust trading policy \(\pi\) form a Robust Markov Perfect Bayesian Equilibrium (RMPBE) $(\pi^*, \pi_{\mathrm{adv}}^*)$, if \(\forall s \in \mathcal S\), \(\forall b\in\Delta(\Theta)\), and admissible macroeconomic perturbations \(M^{\mathrm{adv}}\in\mathcal M\),}
\begin{align*}
\label{eqn:expost}
    \pi^*(a| s,b) &\in \argmax_{\pi} V^{\pi,\pi^*_{\mathrm{adv}}}(s,b),\\
\pi^*_{\mathrm{adv}}(M^{\mathrm{adv}}| s) &\in \argmin_{\pi_{\mathrm{adv}}} V^{\pi^*,\pi_{\mathrm{adv}}}(s,b).
\end{align*}
\end{definition}
We next give several theoretical properties of RMPBE.
\begin{assumption}[Finite-game assumption]
\label{finiteassumption}
\emph{The market observation space \(\mathcal{X}\), the observable state space \(\mathcal{S}\), the categorical regime space \(\Theta\), the trading action space \(\mathcal{A}\), and the macroeconomic space \(\mathcal{M}\) are finite. The macro-conditioned market always have full support. Beliefs take values in a finite set \(\tilde{\mathcal{B}}\subseteq\Delta(\Theta)\) that is closed under the Bayes update, so that the posterior induced by any \(b\in\tilde{\mathcal{B}}\) and any successor state again lies in \(\tilde{\mathcal{B}}\). Rewards are bounded, and \(\gamma\in[0,1)\). The belief update is consistent with Bayes' rule and the induced transition process.}
\end{assumption}
\begin{proposition}[Existence of RMPBE]
\label{prop:existence_rmpbe}
\emph{Under the finite-game assumption, the trading game admits a stationary mixed-strategy robust Markov perfect Bayesian equilibrium.}
\end{proposition}
\noindent\emph{proof sketch.} The proof is done by reducing the game to a Markov game, where equilibrium exists. See full proof in Appendix I.A.

\begin{proposition}[Robust Value Dominance of Belief-Conditioned Policies]
\label{weakdomin}
\emph{Let \(x=(s,b)\), with \(b\in\tilde{\mathcal B}\), and define the robust value of a trading policy by
\begin{equation*}
J_x(\pi):=\min_{\pi_{\mathrm{adv}}\in\Pi_{\mathrm{adv}}}
V^{\pi,\pi_{\mathrm{adv}}}(s,b).
\end{equation*}
For any initial distribution \(\rho\) over \(\mathcal S\times\tilde{\mathcal B}\), define
\begin{align*}
J_{\mathrm{belief}}^\star(\rho)
&:=\max_{\pi\in\Pi_{\mathrm{belief}}}
\mathbb E_{x\sim\rho}\!\left[J_x(\pi)\right],\\
J_{\mathrm{free}}^\star(\rho)
&:=\max_{\pi\in\Pi_{\mathrm{free}}}
\mathbb E_{x\sim\rho}\!\left[J_x(\pi)\right].
\end{align*}
Then
\begin{equation*}
J_{\mathrm{belief}}^\star(\rho)
\geq
J_{\mathrm{free}}^\star(\rho).
\end{equation*}
}
\end{proposition}
\noindent\emph{proof sketch.}  Every belief-free policy can be viewed as a belief-conditioned policy that ignores its belief argument, so \(\Pi_{\mathrm{free}}\subseteq\Pi_{\mathrm{belief}}\). Maximizing the same worst-case objective over the larger policy class therefore cannot decrease its value. See full proof in Appendix~I.B.

\section{Method}

\begin{figure*}[t]
\centering
\includegraphics[width=0.95\textwidth]{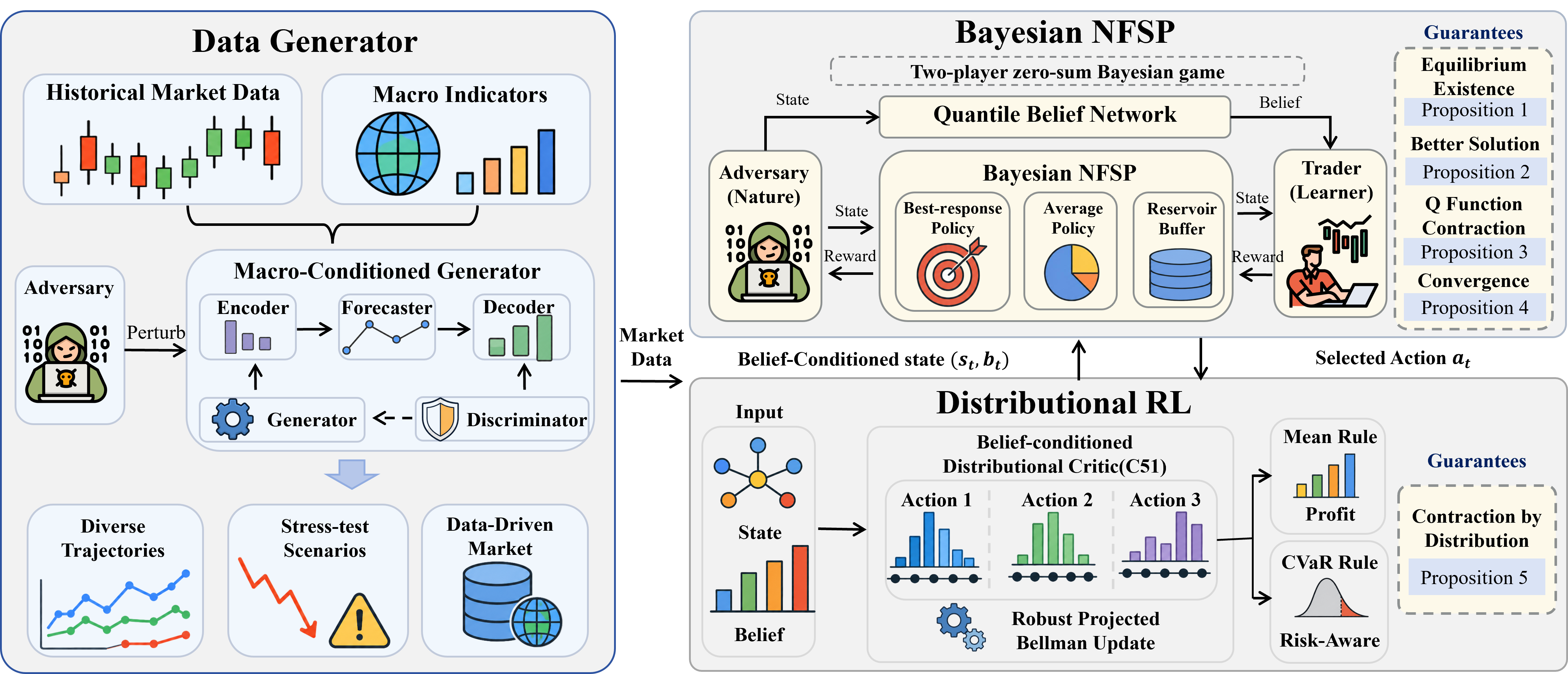}
\caption{
Framework of the proposed distributional Bayesian robust trading method. 
The macro-conditioned generator produces augmented and stress-test market environments from historical prices and macroeconomic indicators. 
Given these environments, Bayesian NFSP learns a robust trading policy via a two-player zero-sum Bayesian game between an adversarial agent and a belief-conditioned trading agent. The agents make decisions via a distributional critic that emphasize profit or risk awareness. Theoretical guarantees are listed for each parts.
}
\label{framework}
\vspace{-0.1in}
\end{figure*}

We now present the method for robust trading. Our method is consisted of three related parts. The first part is a market generator that takes macroeconomic data as input to generate realistic synthetic data under diverse conditions. With market generator, the second part contains an adversary that perturbs macroeconomic data to generate worst-case markets, and a robust trader infers current market regime and maximize profit under this condition, forming a RMPBE. To deal with the aleatoric trading uncertainty, we adapt a distributional value function for robust traders, and demonstrate its convergence via a Bayesian robust projected distributional Bellman operator. The value function gives an explainable understanding of the market and supports flexible decision making capability under different decision rules. The overall framework is illustrated in Fig. \ref{framework}.

\subsection{Data Generator}

In this section, we present a realistic and diverse market simulator for policy training.  Our generator broadly follows the architecture of TimeGAN \cite{yoon2019time}, and modify it to trading setting by adding temporal, inter-instrument, inter-feature and feature-macro correlations.

\subsubsection{Data Transformation}

Raw financial price and volumes contain heterogeneous data with different scales and statistical properties. To handle this heterogeneity, we transform the raw records into a feature set comprising open-to-close return, close-to-close return, low-to-close ratio, high-to-close ratio, and $\log(\text{close} \times \text{volume})$, forming a more structured distribution. For missing entry, we first identify instruments with valid observations at the same time point. We then compute correlation-based weights from historical dependence and impute the missing value by a weighted average of the valid observations. This procedure uses the cross-sectional structure of the market and is therefore more suitable for multi-instrument financial data than simple mean imputation.

\subsubsection{Generator Architecture}

The generator is organized as a latent temporal generation model containing three components, an autoencoder, a forecaster and a generator-discriminator. The three components are pretrained on relevant tasks, while the generator and discriminator is fine-tuned in the learning of robust trading policies for enhanced data generation.

\textbf{Autoencoder.} We capture the inter-instrument, inter-feature and macro-feature correlations via the latent representation of an autoencoder. Specifically, given market data $X_{t, t-L}$ and macroeconomic data $M_{t, t-L}$, the encoder $E(\cdot)$ produce a latent embedding $H_{t, t-L} = E(X_{t-L},M_{t,t-L})$, while a decoder $D(\cdot)$ reconstructs the data from latent embedding via $\hat{X}_{t-L} = D(H_{t, t-L})$, which is trained via standard mean-squared error (MSE) loss:
\begin{equation*}
\begin{aligned}
\mathcal{L}_{e} = \left\| X_{t, t-L} - D\!\left(E(X_{t-L},M_{t,t-L})\right) \right\|_2^2 .
\end{aligned}
\end{equation*}
\textbf{Forecaster.} To capture the autocorrelation structures like volatility clustering and seasonality, we use a forecaster $F(\cdot)$ that predicts the future latent representations $H_{t}$ via past embedding $H_{t, t-L}$. The corresponding loss is a MSE:
\begin{equation*}
\mathcal{L}_{f}=\left\|H_{t}-F(H_{t, t-L})\right\|_2^2.
\end{equation*}
\textbf{Generator and Discriminator.} As common in GANs, the generator $G(\cdot)$ tries to fool the discriminator by generating latent representation $H'_{t, t-L} = G(X_{t, t-L}, M_{t, t-L}, N)$, where $N$ is the noise input to the generator. To generate realistic data, the generator must preserve essential market statistics. Given generated latent $H'_t$, future data is retrieved by first applying the forecaster $F(\cdot)$ to predict future latent, then using decoder $D(\cdot)$ to retrieve $X_t$. Finally, the discriminator $\Phi(\cdot)$ outputs the logits indicating the real and fake of the latent $H_t$. The loss of generator contains two terms.

\emph{(1) Adversarial terms.} The generator $G(\cdot)$ maximize the confusion of discriminator $\Phi(\cdot)$ using the generated latent $H'_{t, t-L}$ and the latent after passing the forecaster $F(H'_{t, t-L})$, via minimizing binary cross-entropy (BCE) loss:
\begin{equation*}
\begin{aligned}
\mathcal{L}_{\mathrm{adv}} = \mathrm{BCE}\!\left(\Phi(H_{t, t-L}'),1\right)+ \mathrm{BCE}\!\left(\Phi(F(H_{t, t-L}')),1\right).
\end{aligned}
\end{equation*} 
\emph{(2) Moment matching.} To preserve the statistical feature of financial data, we match the first and second order moment of the real data $X_t$ and the generated fake data $X_t'$, corresponding to the following loss:
\begin{equation*}
\begin{aligned}
\mathcal{L}_{\mathrm{moments}} = \left| \mu(X_t') - \mu(X_t) \right|_1 + \left| \sqrt{\sigma^2(X_t')} - \sqrt{\sigma^2(X_t)} \right|_1.
\end{aligned}
\end{equation*}
Note that the loss is applied over valid (non-missing) values. The overall loss is the weighted sum of these two terms, which balance the requirement of adversarial realism and matching of key financial statistics.

Finally, the discriminator $\Phi(\cdot)$ is trained to discriminate real latent representations $H_{t, t-L}$ from fake ones, including the generated latent $H'_{t, t-L}$ and the latent after passing the forecaster $F(H'_{t, t-L})$:
\begin{equation*}
\begin{aligned}
\mathcal{L}_{\Phi}=& \mathrm{BCE}(\Phi(H_{t, t-L}),1)
+\mathrm{BCE}(\Phi(H'_{t, t-L}),0) \\
& +\mathrm{BCE}(\Phi(F(H'_{t, t-L})),0).
\end{aligned}
\end{equation*}

\subsection{Bayesian Robust Trading Agent via Adversarial Training}

Given the macro-conditioned generator, our goal is to achieve the robust Markov perfect Bayesian equilibrium,  which its equilibrated policy corresponds to the robust trading policy. Our method includes belief modeling and game-theoretic optimization towards the equilibrium.

\subsubsection{Belief Modeling via Quantile Belief Network}

To handle evolving and often adversarial market conditions, the agent maintains a belief over the latent market regime rather than observing it directly. Because the regime is unobservable, we use the 5-day moving-averaged quantile of close-to-close returns, at levels $[0.05, 0.25, 0.5, 0.75, 0.95]$, as an observable indicator of the regime. Its dispersion and skew track volatility and tail conditions, while temporal smoothing aligns the signal with the persistence of regimes. Systematic deviations of this profile may signal regime changes or adversarial perturbations, prompting a more cautious trading stance. The belief itself is a quantile vector produced by a Quantile Belief Network (QBN), $b_t = \mathrm{QBN}(s_t)$, which outputs a quantile representation of the predictive return distribution that encodes the agent's belief over the regime. Specifically, for each input $s_t$, the QBN jointly embeds the feature and temporal inputs, encodes them with an LSTM to incorporate previous history for better dynamics modeling, which stabilizes the hidden representation with a normalization layer, and applies a linear decoder to output the quantiles. The network is trained with pinball loss. By predicting quantiles rather than assuming a single parametric form, the QBN captures the heavy-tailed, skewed return distributions commonly observed in financial data, and the resulting quantile spread serves as a continuous monitor of partial observability and evolving market conditions.

\subsubsection{Equilibrium Learning via Bayesian Neural Fictitious Self-Play} Our trading agent seeks to achieve the robust Markov perfect Bayesian equilibrium. However, equilibrium learning requires jointly updating the adversary and the trading agent, which introduce a non-stationary environment. Second, the agent is unaware of the true market regime, and must act upon Bayesian belief, further increasing the instability. We solve these problems by Bayesian neural fictitious self-play.

Consider the Q function $Q^{\pi, \pi_{\mathrm{adv}}}(s, a, b)$ defined as:
\begin{equation*}
Q^{\pi, \pi_{\mathrm{adv}}}(s, a, b) = \mathbb E \left[Z^{\pi, \pi_{\mathrm{adv}}}(s, a, b)\right] = \mathbb E_{\pi, \pi_{\mathrm{adv}}} \left[ \sum_{t=0}^\infty  \gamma^t r_t\right],
\end{equation*}
where $Q$ is mean value of a distributional value function $Z$. We define its robust Bellman operator $\mathcal B$ as:
\begin{equation*}
\begin{aligned}
&\mathcal B Q^{\pi, \pi_{\mathrm{adv}}}_*(s, a, b) = \max_{\pi(a|s, b)} \min_{\pi_{\mathrm{adv}}(M^{\mathrm{adv}}|s)} \Big[ r + \gamma \sum_{\theta \in \Theta} p(\theta|s)\\
& \sum_{M \in \mathcal M} p(M|\theta) \sum_{M^{\mathrm{adv}} \in \mathcal M^{\mathrm{adv}}} \pi_{\mathrm{adv}}(M^{\mathrm{adv}}|s) \\
& \sum_{X' \in \mathcal X^L} p(X'|M + \epsilon M^{\mathrm{adv}}, X)
  \sum_{a' \in \mathcal A} \pi(a'|s', b') Q^{\pi, \pi_{\mathrm{adv}}}_*(s', a', b') \Big].
\end{aligned}
\end{equation*}
Here $M\sim p(M\mid\theta)$ is the clean macroeconomic factor implicitly conditioned on the market regime $\theta$. The adversary perturbs it to $\tilde{M}=M+\epsilon M^{\mathrm{adv}}$ with $M^{\mathrm{adv}}\in\mathcal M^{\mathrm{adv}}$ and budget $\epsilon$, and the generator transitions the market by $p(X'\mid\tilde{M},X)$.
Note that the perturbed macroeconomic factor $\tilde{M}=M + M_{\mathrm{adv}}$ includes adversary perturbations.

\begin{proposition}[Contraction of the robust Bellman operator]
\label{prop:qcontraction}
\emph{Under Assumption \ref{finiteassumption}, the robust Bellman operator $\mathcal B$ is a contraction operator.}
\end{proposition}
\noindent\emph{proof sketch.} The proof is done by combining the standard convergence proof of Q function with adversaries and Bayesian belief update. See full proof in Appendix I.C.

To stabilize the game-theoretic dynamics in training, we modify NSFP \cite{heinrich2016deep} and introduce Bayesian NFSP with changing belief. Given $Q$ function $Q^{\pi, \pi_{\mathrm{adv}}}(s, a, b)$ updated by Bellman equation above, the adversary and trader make decisions using a best-response policy $\pi^{\mathrm{BR}} = \argmax_{\pi}Q^{\pi, \pi_{\mathrm{adv}}}$ and $\pi^{\mathrm{BR}}_{\mathrm{adv}} = \argmin_{\pi_{\mathrm{adv}}}Q^{\pi, \pi_{\mathrm{adv}}}$. To stabilize the policy of the adversary and trader, we save the best response policy in reservoir buffer $\mathcal D_{\pi}$ and $\mathcal D_{\mathrm{adv}}$, and use them to learn an average policy $\bar{\pi}_{\mathrm{adv}}$ for adversary and $\bar{\pi}$ for trader via supervised learning. Since the policy evolves slower and can be seen as quasi-static, this design mitigates the non-stationary caused by agent update. For the adversary, the supervised loss is:
\begin{equation*}
\mathcal{L}_{\mathrm{SL}}^{\mathrm{adv}}=-\mathbb{E}_{(s, M^{\mathrm{adv}})\sim\mathcal{D}_{\mathrm{adv}}}
\log\bar{\pi}_{\mathrm{adv}}(M^{\mathrm{adv}}|s).
\end{equation*}
For the trader, the supervised loss is:
\begin{equation*}
\mathcal{L}_{\mathrm{SL}}^{\pi}=-\mathbb{E}_{(s,a, b)\sim\mathcal{D}_{\pi}}\log \bar{\pi}(a| s, b).
\end{equation*}
Finally, we establish convergence for Bayesian NFSP. We note that this guarantee is established for the tabular case without function approximation. Currently, establishing convergence guarantee with function-approximation setting remains an open problem, as the neural-network parameterization induces a nonconvex–nonconcave saddle-point objective that is difficult to analyze.
\begin{proposition}[Consistency of tabular Bayesian fictitious self-play]
\label{prop:nfsp_consistency}
\emph{Consider game $\mathcal G$ under finite-game assumption in Assumption \ref{finiteassumption}. Suppose exact best responses are computed in the tabular game and beliefs are updated consistently. If the average policies become asymptotically mutual best responses, so that each player's incentive to deviate vanishes uniformly over belief states, then any limit point \((\bar{\pi}^{\ast},\bar{\pi}_{\mathrm{adv}}^{\ast})\) of the average policy pair, together with the limiting belief system, is a RMPBE.}
\end{proposition}
\noindent\emph{proof sketch.} The proof is done by reducing the game to a Markov game over belief states, where vanishing mutual best response leads to RMPBE. See full proof in Appendix I.F.

\subsection{Flexible Decision Making via Distributional RL}
Finally, to counter the aleatoric uncertainty in trading, we use distributional RL to model the uncertainties in the market. We first provide the distributional robust Bellman operator for the critic and establish its contraction. Next, we implement it on C51 backbone. Finally, we discuss how it supports flexible risk-averse decision rules.

\subsubsection{Belief-Conditioned Distributional Critic}

Financial market are inherently noisy, heavy-tailed, and non-stationary, where similar input rarely maps to the same outcomes. In fact, even with nearly identical histories, the market can exhibit large, irreducible outcome dispersion compounded by aleatoric uncertainties such as noise-trader risk \cite{de1990noise}. While outcomes are full of uncertainty, conventional RL methods consider scalar expectation of returns, ignoring the rich distributional information inherent in the market. In this section, we use a distributional critic to better represent such inherent market uncertainties. Specifically, let $Z^{\pi, \pi_{\mathrm{adv}}}(s, a, b) \overset{D}{=} \sum_{t=0}^\infty  \gamma^t r_t$, we define the distributional robust Bellman operator $\mathcal B^{D}$ as:
\begin{equation*}
\begin{aligned}
&\mathcal B^{D} Z^{\pi, \pi_{\mathrm{adv}}}(s, a, b) =  r + \gamma \sum_{\theta \in \Theta} p(\theta|s)
  \sum_{M} p(M|\theta) \\
& \sum_{M^{\mathrm{adv}}} \pi_{\mathrm{adv}}(M^{\mathrm{adv}}|s)
  \sum_{X'} p(X'|M + \epsilon M^{\mathrm{adv}}, X) \\
& \sum_{a' \in \mathcal A} \pi(a'|s', b') Z^{\pi, \pi_{\mathrm{adv}}}(s', a', b').
\end{aligned}
\end{equation*}
\begin{proposition}[Contraction of the distributional robust Bellman operator]
\label{prop:zcontraction}
\emph{Under Assumption \ref{finiteassumption}, the distributional robust Bellman operator $\mathcal B^D$ is a $\sqrt{\gamma}$-contraction in the supremal Cramér metric with fixed $(\pi, \pi_{\mathrm{adv}})$ pairs.}
\end{proposition}
\noindent\emph{proof sketch.} For fixed policies, $\mathcal B^{D}$ is an affine pushforward, the $\gamma$-rescaling contracts the Cramér metric by $\sqrt{\gamma}$, while fixed-weight mixing is non-expansive. Taking the supremum yields a $\sqrt{\gamma}$-contraction. See full proof in Appendix~I.D.

\textbf{Remark 1.} The proof establishes the geometric convergence of distributional policy evaluation. For any fixed policy pair $(\pi,\pi_{\mathrm{adv}})$, value iteration under $\mathcal{B}^{D}$ converges in $\bar{\ell}_2$ to the unique fixed-point return distribution $Z^{\pi,\pi_{\mathrm{adv}}}$.


\textbf{Remark 2.} This guarantee is confined to policy evaluation. As shown in \cite{bellemare2017distributional}, the distributional optimality operator is not a contraction in any metric, since greedy policy extraction selects actions through a scalar functional of the distributions, which is discontinuous and admits multiple optima. Consequently, the convergence guarantee relies on mean-based decision making instead of arbitrary decision rules. Appendix~I.E makes this precise for the categorical implementation. For a fixed trading policy and its stationary worst-case adversary, and under a support condition on $[V_{\min},V_{\max}]$, the projected C51 iteration converges to a unique categorical fixed point whose mean is exactly the robust action value $Q^{\pi,\mathrm{rob}}$, which is the quantity the mean-based rule acts on.

\textbf{Remark 3.} While control optimality relies on the mean decision rule, modeling the full distribution yields a richer representation of market risk, capturing the aleatoric dispersion, skew, and tail behavior that the mean discards, and empirically enables risk-sensitive decision rules like CVaR at deployment.

\subsubsection{Practical Implementation}

We implement the distributional critic using C51 \cite{bellemare2017distributional}, which discretize the value distribution as a fixed support of $K$ bins. Given the value range $[V_{\mathrm{min}}, V_{\mathrm{max}}]$, each bin $z_i$ is placed at $\{z_i = V_{\mathrm{min}} + i \Delta z : 0\leq i<K\}$, with $\Delta z = \frac{V_{\mathrm{max}}-V_{\mathrm{min}}}{K-1}$. The weight of each bin is represented by $\phi(s, a, b) \in \mathbb R^K$, while taking the softmax over $\phi$ gives the probability $p_i$ of each individual bins. In this way, the return distribution can be represented by $Z^{\pi, \pi_{\mathrm{adv}}}(s,a,b)=\sum_{i=1}^{N}p_i(s,a,b)\delta_{z_i}$.

In our case, the distributional robust Bellman operator $\mathcal B^D$ is defined over regime belief $p(\theta|s)$, perturbation $\tilde{M} = M + \epsilon M^{\mathrm{adv}}$ and market generator $p(X'|\tilde{M}, X)$. Empirically, the update $\mathcal B^D$ in its sampled form can be written as:
\begin{equation*}
\begin{aligned}
\big(\Pi_{\mathcal{C}}\mathcal{B}^{D} &p(s,a,b)\big)_i \\
&=\sum_{j=0}^{K-1}\left[1-\frac{\big|[\,r+\gamma z_j\,]_{V_{\min}}^{V_{\max}}-z_i\big|}{\Delta z}\right]_0^{1}\, p_j(s',a',b').
\end{aligned}
\end{equation*}
Here, $\Pi_{\mathcal{C}}$ is used to project the weight of transformed bins by $\mathcal B^D$ to nearby bins in the set $\{z_i\}_{0 \leq i<K}$. Finally, the loss is the cross-entropy between the projected distribution $\Pi_{\mathcal{C}}\mathcal{B}^{D} (p)_i$ and the predicted distribution $p_i$:
\begin{equation*}
\mathcal L(\phi)=-\sum_{i=0}^{K-1}\Big(\Pi_{\mathcal{C}}\mathcal{B}^{D}\,p(s,a,b)\Big)_i\log p_i(s,a,b),
\end{equation*}
This loss replaces the squared TD error of the scalar critic. The result is a distributional value function which enables flexible decision making of trading agent.

\begin{table*}[!t]
\centering
\caption{Main trading results on nine ETFs. ARR and SR are higher-is-better, while MDD is lower-is-better. The best and second-best results are highlighted.}
\label{tab:main_results}
\vspace{-0.08in}

\fontsize{6.7pt}{7.1pt}\selectfont
\setlength{\tabcolsep}{1.6pt}
\renewcommand{\arraystretch}{0.84}

\begin{tabular*}{\textwidth}{@{\extracolsep{\fill}}>{\bfseries}c l *{10}{r}@{}}
\toprule
Metric & Method & DBB & DBC & FXB & FXY & GLD & IWM & QQQ & SPY & UNG & Avg. \\
\midrule

\multirow{14}{*}{ARR($\uparrow$)}
& Buy-and-Hold & 0.02 & 11.78 & -3.08 & -9.18 & 4.77 & -3.28 & 7.92 & 7.72 & -18.71 & -0.23 \\
& DQN & 13.59 & 11.78 & 3.30 & 8.22 & 5.35 & 10.71 & 7.48 & 7.94 & 18.85 & 9.69 \\
& NA & 2.79 & 15.70 & 5.00 & 7.54 & 7.66 & 11.30 & 9.14 & 6.40 & 23.84 & 9.93 \\
& Robust Trading Agent & 13.93 & 9.27 & 3.21 & 1.63 & 9.25 & 12.96 & 8.37 & 9.62 & 25.46 & 10.41 \\
& RoM-Q & 16.26 & 13.00 & 2.82 & 13.78 & 8.06 & 13.31 & 9.02 & 7.52 & 27.17 & 12.33 \\
& RARL & 6.53 & 12.37 & 0.11 & 8.04 & 1.37 & 8.16 & 8.53 & 8.05 & 26.74 & 8.88 \\
& DS & 5.89 & 10.21 & 1.54 & 9.67 & 6.37 & 9.06 & 7.70 & 5.42 & 18.62 & 8.28 \\
& EHFT & 5.94 & 8.25 & 3.65 & 11.77 & 7.23 & 11.25 & 8.17 & 5.53 & 24.33 & 9.57 \\
& CDQN & 4.68 & 8.53 & 2.70 & 5.99 & 6.48 & 6.32 & 6.96 & 4.74 & 18.71 & 7.23 \\
& w/o Adv & 13.04 & 12.77 & 2.70 & 13.15 & 7.75 & 15.32 & 11.47 & 7.23 & 24.92 & 12.04 \\
& IPG & 2.55 & 10.62 & 4.15 & 11.39 & 5.81 & 13.43 & 11.24 & 5.63 & 16.79 & 9.07 \\
& Ours-Scalar & 26.03 & 15.29 & 5.13 & 15.14 & \second{8.96} & 17.32 & 19.03 & 12.31 & \second{29.12} & 16.48 \\
& Ours-Mean & \best{29.21} & \best{18.17} & \best{6.97} & \best{17.20} & \best{9.98} & \best{22.56} & \best{20.62} & \best{15.36} & \best{33.77} & \best{19.32} \\
& Ours-CVaR & \second{26.07} & \second{17.43} & \second{5.57} & \second{15.74} & 8.94 & \second{18.88} & \second{19.17} & \second{13.83} & 27.93 & \second{17.06} \\

\addlinespace[1pt]
\midrule

\multirow{14}{*}{SR($\uparrow$)}
& Buy-and-Hold & 0.19 & 0.99 & -0.49 & -1.73 & 0.66 & -0.05 & 0.71 & 0.82 & -0.18 & 0.10 \\
& DQN & 1.08 & 1.00 & 0.87 & 1.39 & 0.82 & 1.13 & 0.68 & 0.84 & 0.93 & 0.97 \\
& Robust Trading Agent & 1.61 & 0.98 & 0.67 & 0.38 & 1.20 & 1.03 & 0.74 & 1.29 & 1.05 & 0.99 \\
& NA & 0.45 & 1.28 & 0.94 & 1.29 & 1.08 & 0.99 & 0.78 & 0.74 & 1.03 & 0.95 \\
& RoM-Q & 1.22 & 1.06 & 0.61 & 2.13 & 1.13 & 1.01 & 0.77 & 0.81 & 1.09 & 1.09 \\
& RARL & 0.83 & 1.11 & 0.08 & 1.56 & 0.91 & 0.76 & 0.83 & 0.89 & 1.07 & 0.89 \\
& DS & 0.65 & 0.93 & 0.46 & 1.85 & 1.03 & 0.80 & 0.69 & 0.76 & 0.92 & 0.90 \\
& EHFT & 0.60 & 0.89 & 0.76 & 1.81 & 1.00 & 1.22 & 0.72 & 0.73 & 1.03 & 0.97 \\
& CDQN & 0.60 & 0.83 & 0.62 & 1.12 & 0.86 & 0.66 & 0.65 & 0.57 & 0.92 & 0.76 \\
& w/o Adv & 1.02 & 1.31 & 0.62 & 2.43 & 1.09 & 1.20 & 0.91 & 0.78 & 1.05 & 1.16 \\
& IPG & 0.37 & 0.95 & 1.02 & 1.83 & 1.01 & 1.11 & 0.93 & 0.69 & 0.88 & 0.98 \\
& Ours-Scalar & 1.86 & 1.34 & 1.07 & 2.51 & 1.20 & 1.41 & 1.29 & 1.20 & 1.10 & 1.44 \\
& Ours-Mean & \best{2.10} & \best{1.64} & \best{1.46} & \best{2.79} & \best{1.30} & \best{1.55} & \best{1.46} & \best{1.67} & \best{1.22} & \best{1.69} \\
& Ours-CVaR & \second{1.88} & \second{1.58} & \second{1.21} & \second{2.63} & \second{1.28} & \second{1.42} & \second{1.37} & \second{1.32} & \second{1.12} & \second{1.53} \\

\addlinespace[1pt]
\midrule

\multirow{14}{*}{MDD($\downarrow$)}
& Buy-and-Hold & 35.11 & 27.78 & 24.97 & 31.79 & 21.03 & 33.13 & 35.62 & 25.36 & 86.62 & 35.71 \\
& DQN & 33.33 & 27.68 & 12.75 & 13.94 & 12.81 & \second{19.60} & 35.54 & 19.64 & 53.86 & 25.46 \\
& Robust Trading Agent & 12.70 & 16.78 & 10.42 & 22.32 & 11.14 & 23.90 & 34.04 & 13.34 & 63.87 & 23.17 \\
& NA & 15.61 & 19.95 & 11.77 & 11.53 & 12.96 & 22.58 & 36.16 & 22.56 & 52.53 & 22.85 \\
& RoM-Q & 21.38 & 16.76 & 9.23 & 10.64 & 19.30 & 29.71 & 33.96 & 26.14 & 54.92 & 24.67 \\
& RARL & 11.87 & 29.23 & 7.95 & 9.65 & \best{2.84} & 25.71 & 30.68 & 16.13 & 51.20 & 20.58 \\
& DS & 20.60 & 18.58 & 10.21 & \second{5.74} & 11.86 & 26.37 & 35.61 & 16.54 & 79.52 & 25.00 \\
& EHFT & 29.95 & 27.74 & 10.76 & 11.25 & 12.06 & 28.42 & 35.62 & 13.72 & 70.64 & 26.68 \\
& CDQN & 30.29 & 28.79 & 16.92 & 10.59 & 21.56 & 25.68 & 37.05 & 25.36 & 42.91 & 26.57 \\
& w/o Adv & 24.21 & 21.83 & 16.92 & 6.55 & 15.53 & 27.55 & 28.54 & 17.63 & 50.54 & 23.26 \\
& IPG & 25.33 & 19.58 & 9.52 & 13.47 & 10.10 & 31.58 & 29.72 & 24.32 & 62.99 & 25.18 \\
& Ours-Scalar & \second{11.00} & 16.50 & \second{7.62} & 5.80 & 8.33 & 24.92 & 24.71 & \second{12.03} & 49.37 & \second{17.81} \\
& Ours-Mean & 19.05 & \second{15.38} & 10.67 & 15.58 & 13.60 & 23.75 & \second{22.92} & 14.39 & \second{39.21} & 19.39 \\
& Ours-CVaR & \best{9.28} & \best{14.69} & \best{6.94} & \best{5.15} & \second{7.32} & \best{18.93} & \best{19.43} & \best{11.19} & \best{36.51} & \best{14.38} \\
\bottomrule
\end{tabular*}
\vspace{-0.14in}
\end{table*}

\subsubsection{Decision Rules} 

A central advantage of learning the full return distribution is that a single trained critic supports diverse decision rules, each obtained by applying a different functional to the learned distribution without retraining. This flexibility matters because investors are often loss-averse, weighting losses more heavily than equivalent gains, and in practice must control drawdown and tail exposure rather than merely maximize expected profit. To meet these requirements, we propose a risk-neutral decision rule that acts on the mean value to maximize profit, and a risk-sensitive decision rule based on the Conditional Value-at-Risk (CVaR) measure, which targets the downside of the return distribution, allowing the deployed policy to be matched to a user's risk preference.

\noindent\textbf{Mean-based rule.} We first introduce the mean-based rule to maximize profit. Given the set of atoms $\{z_i\}_{0 \leq i<K}$ and probabilities $\{p_i\}_{0 \leq i<K}$, the mean-based rule selects action:
\begin{equation*}
a_{\mathrm{mean}}\in\arg\max_{a\in\mathcal{A}} \sum_{i=1}^{N}p_i(s,a,b)z_i.
\end{equation*}
\textbf{CVaR-based rule.} While it can achieve high profit, the mean-based rule optimizes expected return alone and may therefore take on excessive risk like highly leveraged positions, and can violate regulatory constraints that require bounded drawdown. The CVaR measure offers a principled means of risk control at an arbitrary tail level \(\alpha\in(0,1)\), selecting action:
\begin{equation*}
a_{\mathrm{CVaR}_\alpha} \in \arg\max_{a\in\mathcal A}\sup_{\tau\in\mathbb R}\left\{\,\tau-\frac{1}{\alpha}\sum_{i=0}^{K-1} p_i(s,a,b)\,(\tau-z_i)^{+}\right\},
\end{equation*}
where the supremum is attained at some $\tau \in \{z_i\}_{0 \leq i<K}$. Together, these rules support flexible decision making at deployment. Moreover, other decision rules can be instantiated from the same learned distribution without retraining, according to the trader's requirements. The full training procedure is summarized in Appendix II.

\section{Experiments} 

\subsection{Experimental Setup}

\textbf{Datasets.}
We evaluate all methods on nine ETFs from three macro-sensitive asset categories: commodities, foreign exchange, and equity indices. The commodity ETFs include \textbf{DBB}, \textbf{DBC}, \textbf{GLD}, and \textbf{UNG}; the foreign exchange ETFs include \textbf{FXB} and \textbf{FXY}; and the equity index ETFs include \textbf{IWM}, \textbf{QQQ}, and \textbf{SPY}. These ETFs provide a diverse testbed because their price dynamics are affected by both market-level technical patterns and broader macroeconomic conditions. We use a chronological split to evaluate out-of-sample generalization: data from 2021 to 2024 are used for testing, data from 2018 to 2020 are used for validation, and the remaining historical data are used for training. The same split is used for market generation and policy learning to avoid information leakage. Following the macro-conditioned formulation, we use 46 macroeconomic indicators from FRED as macro conditions for market generation and adversarial perturbation.

\textbf{Compared methods.}
We compare the proposed method with representative trading baselines from rule-based trading, value-based RL, robust RL, adversarial training, and risk-aware trading. Specifically, the compared methods include: (1) \textbf{Buy-and-Hold}, which keeps a long position throughout the test period; (2) \textbf{DQN}~\cite{mnih2015human}, a standard value-based RL baseline; (3) \textbf{Robust Trading Agent}~\cite{heinrich2016deep}, which uses QBN and NFSP with scalar Q-learning; (4) \textbf{Na\"ive Adversarial}, which replaces the learned adversary with random perturbations; (5) \textbf{RoM-Q}~\cite{nisioti2021robust}, which generates perturbations by minimizing the trader's Q-value; (6) \textbf{RARL}~\cite{pinto2017robust}, a robust RL baseline trained against an adversarial policy; (7) \textbf{DeepScalper}~\cite{sun2022deepscalper}, a specialized RL trading method; (8) \textbf{EarnHFT}~\cite{qin2024earnhft}, a hierarchical RL method for financial trading; and (9) \textbf{CDQN-rp}~\cite{zhu2022quantitative}, a risk-aware value-based trading method.

We also include two diagnostic variants to examine the contribution of key components in the robust trading pipeline: (10) \textbf{w/o adv agent} removes the adversarial macro-perturbation agent and uses random perturbations instead; and (11) \textbf{IPG} replaces Bayesian NFSP with independent policy gradient. In addition, we report three variants of our framework. \textbf{\emph{Ours-Scalar}} uses the same macro-conditioned generator, adversarial perturbation, QBN-based belief inference, and Bayesian NFSP, but evaluates each action with a scalar critic. \textbf{\emph{Ours-Mean}} replaces the scalar critic with a belief-conditioned distributional critic and selects actions according to the mean of the learned return distribution. \textbf{\emph{Ours-CVaR}} uses the same distributional critic but selects actions according to the lower-tail CVaR score. Unless otherwise specified, \textbf{\emph{Ours-CVaR}} uses $\alpha=0.1$.

\textbf{Implementation details.}
All methods are evaluated on the same test period with transaction costs. Hyperparameters are selected on the validation set and then fixed during testing. The macro-conditioned generator uses LSTM-based encoder, decoder, forecaster, and discriminator modules. For \emph{Ours-Mean} and \emph{Ours-CVaR}, the distributional critic follows the C51 formulation with $N=51$ atoms for each action. The network outputs action-atom logits, which are converted into categorical probabilities through a softmax operation. \emph{Ours-Mean} scores each action by the expectation of the learned categorical distribution, while \emph{Ours-CVaR} scores each action by its lower-tail CVaR value. We further vary $\alpha$ in $\{0.05,0.1,0.2\}$ to study the sensitivity of the CVaR-based decision rule.

\textbf{Evaluation metrics.}
We evaluate trading performance using annual return rate (ARR), Sharpe ratio (SR), and maximum drawdown (MDD). ARR measures profitability and is computed as $\mathrm{ARR}=((V_T-V_0)/V_0)\times(C/T)$, where $V_0$ and $V_T$ denote the initial and final portfolio values, $T$ is the number of trading days, and $C=252$. SR measures risk-adjusted return and is computed as $\mathrm{SR}=\mathbb{E}[\mathbf{r}]/\sigma[\mathbf{r}]$, where $\mathbf{r}$ denotes daily returns. MDD measures downside risk and is computed as $\mathrm{MDD}=\max_{1\leq t\leq T}(\max_{1\leq \tau\leq t}V_\tau-V_t)/\max_{1\leq \tau\leq t}V_\tau$. Higher ARR and SR indicate better profitability and risk-adjusted return, while lower MDD indicates stronger drawdown control.

\subsection{Main Results}

Table~\ref{tab:main_results} reports the out-of-sample performance on nine ETFs. The proposed distributional variants achieve the strongest average results. For profitability, \textbf{\emph{Ours-Mean}} obtains the highest average ARR of $19.32\%$, outperforming the best external baseline \textbf{RoM-Q} with $12.33\%$ average ARR. For risk-adjusted return, \textbf{\emph{Ours-Mean}} achieves the highest average SR of $1.69$, while the strongest comparison method obtains $1.16$. For downside-risk control, \textbf{\emph{Ours-CVaR}} achieves the lowest average MDD of $14.38\%$, improving over the strongest external baseline \textbf{RARL} with $20.58\%$ average MDD.

The diagnostic variants isolate the contribution of the Bayesian robust trading pipeline. 
\textbf{\emph{Ours-Scalar}} is used as the reference because it keeps the full robust pipeline but uses a scalar critic. 
Removing the adversarial macro-perturbation module, \textbf{w/o adv agent} decreases ARR from $16.48\%$ to $12.04\%$ and increases MDD from $17.81\%$ to $23.26\%$, showing the value of targeted stress generation. 
Replacing Bayesian NFSP with independent policy gradient, \textbf{IPG} further drops to $9.07\%$ ARR, $0.98$ SR, and $25.18\%$ MDD, showing that Bayesian NFSP better stabilizes robust two-player learning.

We next evaluate the distributional extension by comparing variants built on the same robust pipeline. 
Compared with \textbf{\emph{Ours-Scalar}}, \textbf{\emph{Ours-Mean}} increases ARR from $16.48\%$ to $19.32\%$ and SR from $1.44$ to $1.69$, showing stronger return-oriented action evaluation. 
\textbf{\emph{Ours-CVaR}} reduces MDD from $17.81\%$ to $14.38\%$, showing stronger downside-risk control through the lower-tail decision rule.

\subsection{Risk-Preference Analysis}
\label{sec:risk_preference_analysis}

We further examine how the learned return distribution supports different risk preferences. 
\textbf{\emph{Ours-Mean}} and \textbf{\emph{Ours-CVaR}} share the same generator, adversarial training, belief inference, Bayesian NFSP, and distributional critic, and differ only in the decision functional applied to the return distribution. 
We analyze this flexibility from two perspectives: the effect of the CVaR tail level and the resulting trading behavior under changing market conditions.

\subsubsection{Effect of CVaR Tail Level}
\label{sec:alpha_ablation}

We vary the CVaR tail level $\alpha \in \{0.05,0.1,0.2\}$ while keeping all other components fixed. 
Table~\ref{tab:alpha_ablation} reports ARR, SR, and MDD on \textbf{DBB}, \textbf{SPY}, and \textbf{UNG}. 
Here, \textbf{Mean} denotes \textbf{\emph{Ours-Mean}}, while \textbf{CVaR}$_\alpha$ denotes \textbf{\emph{Ours-CVaR}} with tail level $\alpha$.

\begin{table}[ht]
\centering
\caption{Ablation study on the CVaR tail level $\alpha$. Higher ARR and SR are better, while lower MDD is better.}
\label{tab:alpha_ablation}
\vspace{-0.08in}
\scriptsize
\setlength{\tabcolsep}{1.8pt}
\renewcommand{\arraystretch}{0.88}
\begin{tabular*}{\columnwidth}{@{\extracolsep{\fill}}lrrrrrrrrr@{}}
\toprule
\multirow{2}{*}{Method}
& \multicolumn{3}{c}{DBB}
& \multicolumn{3}{c}{SPY}
& \multicolumn{3}{c}{UNG} \\
\cmidrule(lr){2-4} \cmidrule(lr){5-7} \cmidrule(lr){8-10}
& ARR & SR & MDD
& ARR & SR & MDD
& ARR & SR & MDD \\
\midrule
Mean
& \best{29.21} & \best{2.10} & 19.05
& \best{15.36} & \best{1.67} & 14.39
& \best{33.77} & \best{1.22} & 39.21 \\

CVaR$_{0.05}$
& 25.85 & 1.75 & \best{7.04}
& 12.21 & 1.25 & \best{9.78}
& 25.37 & 1.04 & \best{24.45} \\

CVaR$_{0.10}$
& 26.07 & 1.88 & \second{9.28}
& 13.83 & 1.32 & \second{11.19}
& 27.93 & 1.12 & \second{36.51} \\

CVaR$_{0.20}$
& \second{28.80} & \second{2.07} & 15.28
& \second{14.43} & \second{1.41} & 12.02
& \second{30.70} & \second{1.19} & 39.54 \\
\bottomrule
\end{tabular*}
\vspace{-0.12in}
\end{table}


The results show a clear risk--return tradeoff controlled by $\alpha$. 
A smaller tail level emphasizes more adverse outcomes: \textbf{CVaR}$_{0.05}$ achieves the lowest MDD on all three ETFs, reducing MDD to $7.04\%$, $7.74\%$, and $24.45\%$ on \textbf{DBB}, \textbf{SPY}, and \textbf{UNG}, respectively, demonstrating the most conservative trading behavior with less drawback. 
Increasing $\alpha$ places more weight on less extreme outcomes and improves profitability; \textbf{CVaR}$_{0.20}$ consistently achieves higher ARR and SR than \textbf{CVaR}$_{0.05}$. 
The default \textbf{CVaR}$_{0.10}$ provides a balanced tradeoff between return and drawdown, while other $\alpha$ can be flexibly selected without training to accommodate diverse regulatory risks. 
These results confirm that the same learned return distribution can support different levels of risk sensitivity by adjusting only the tail functional.

\subsubsection{Trading Behavior under Changing Market}
\label{sec:trading_behavior_analysis}

\begin{figure*}[!t]
\centering
\subfloat[DQN]{
    \includegraphics[width=0.31\textwidth]{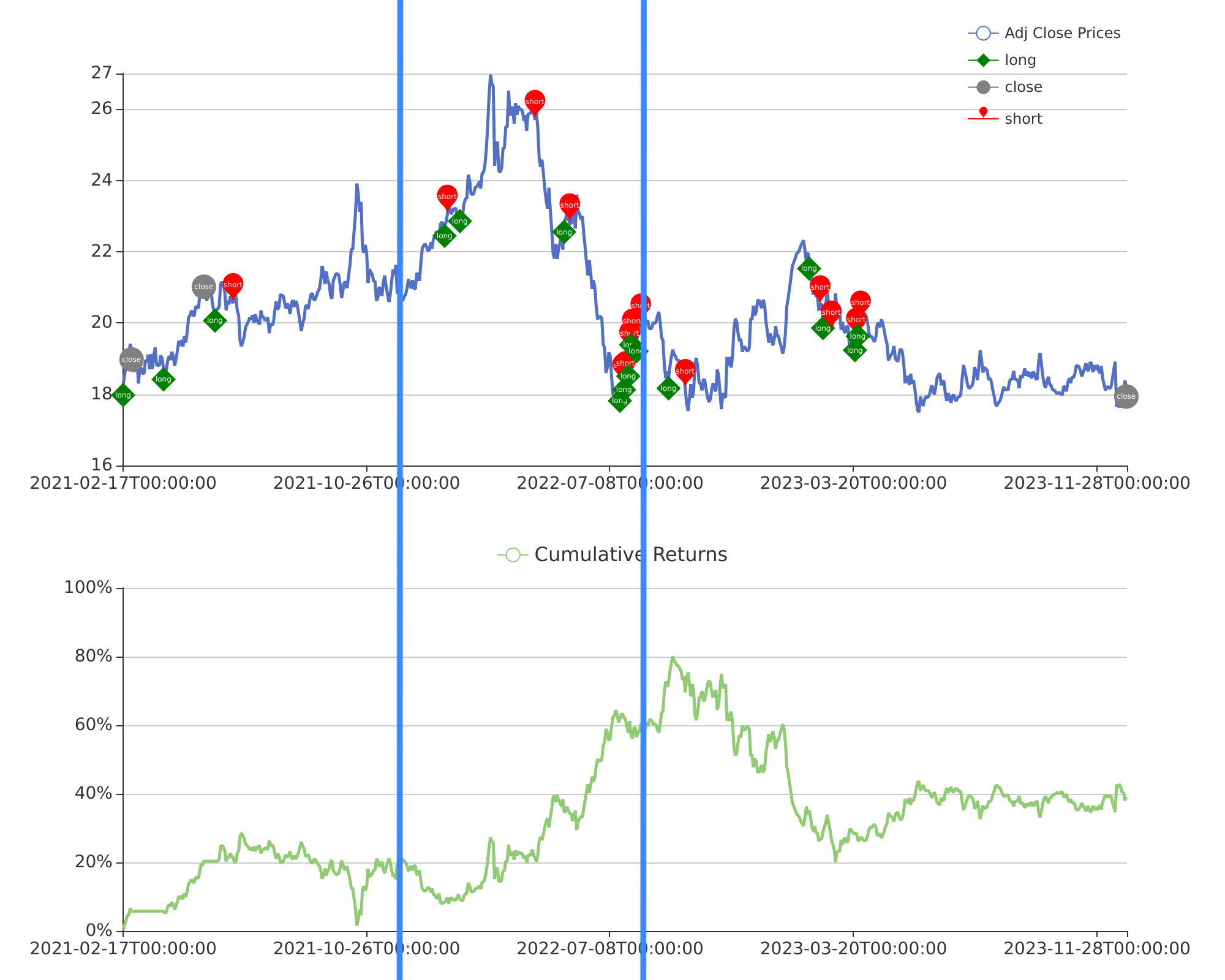}
    \label{fig:dbb_dqn}
}
\hfill
\subfloat[RARL]{
    \includegraphics[width=0.31\textwidth]{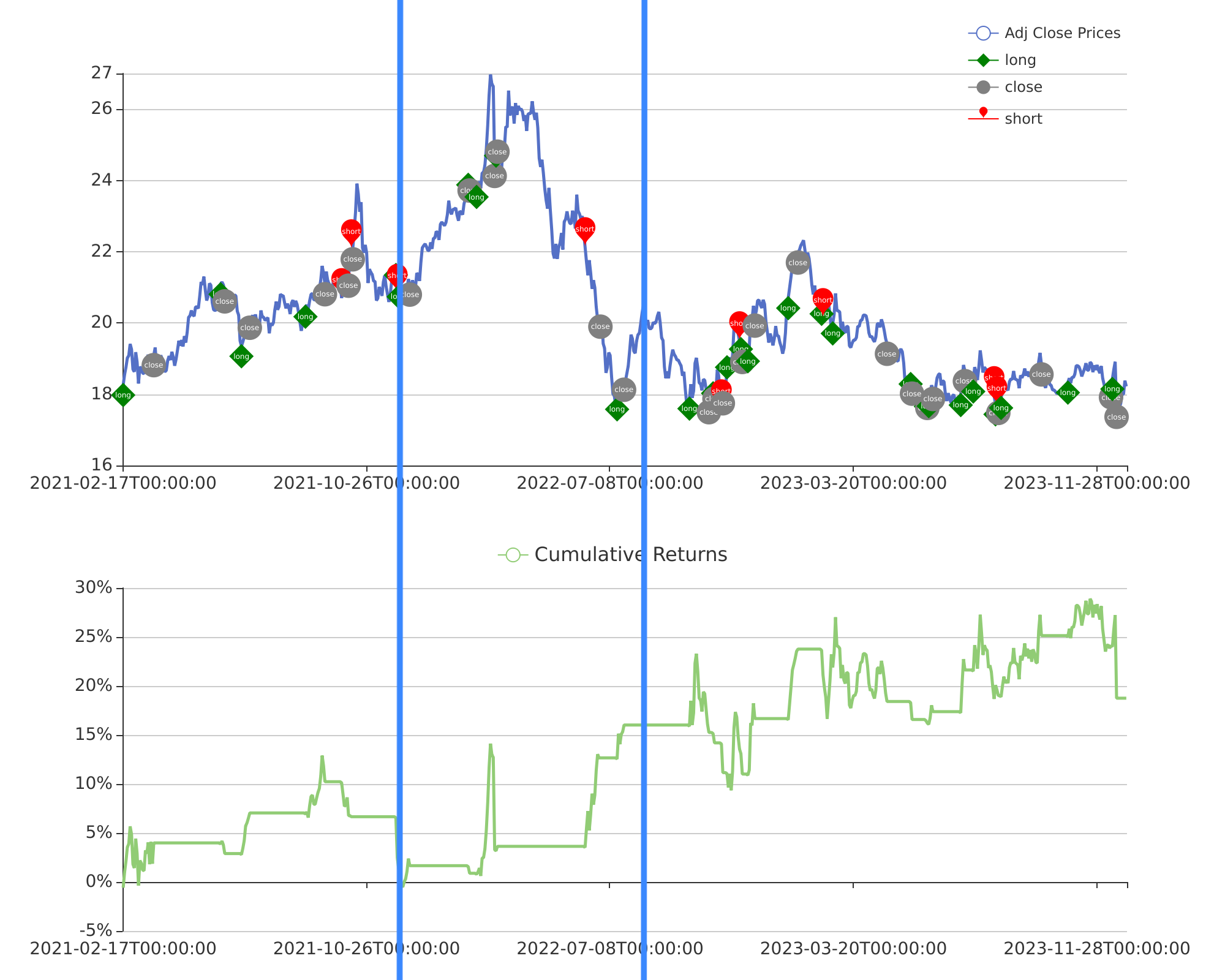}
    \label{fig:dbb_rarl}
}
\hfill
\subfloat[Ours-Scalar]{
    \includegraphics[width=0.31\textwidth]{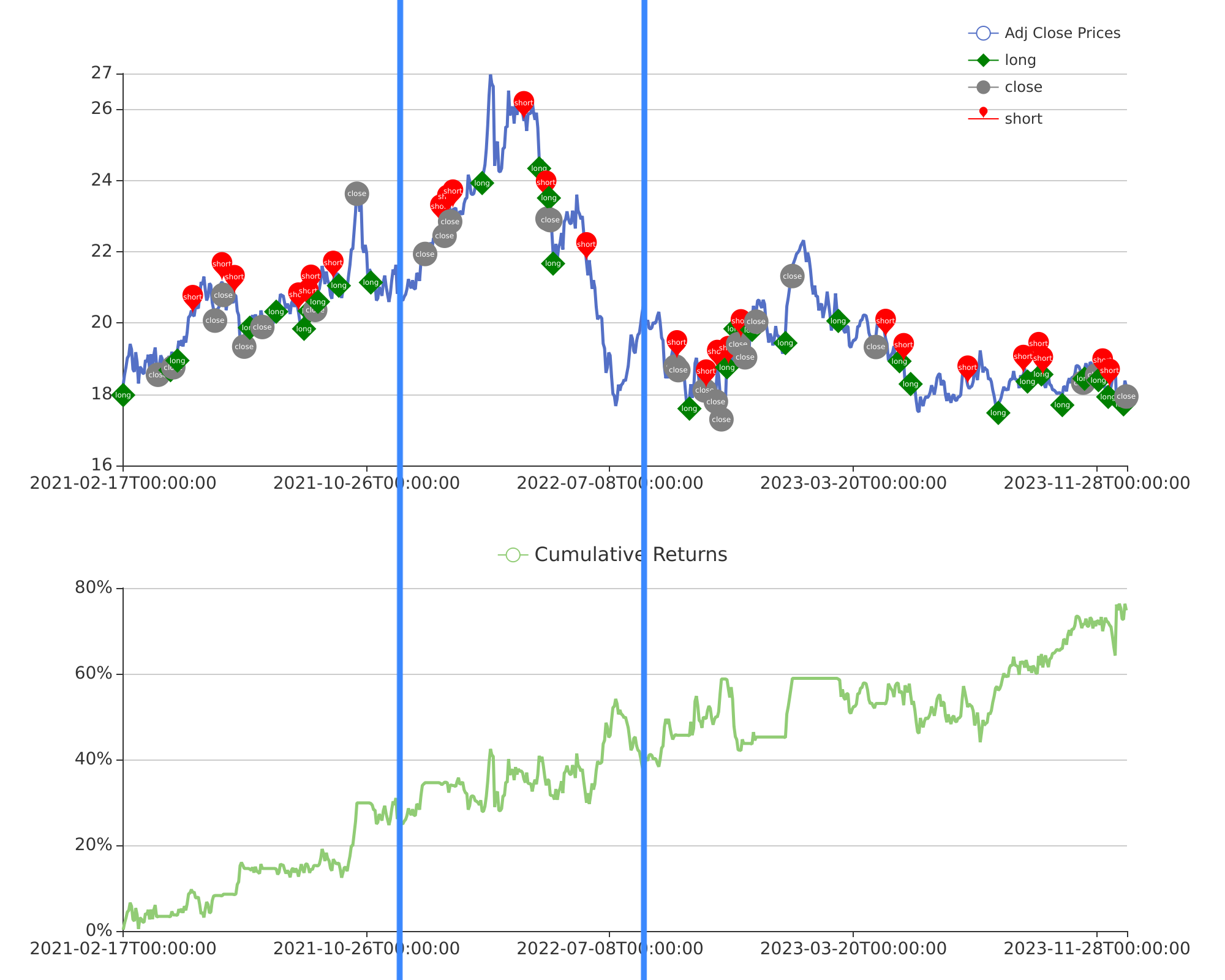}
    \label{fig:dbb_ours}
}

\vspace{0.03in}

\subfloat[Ours-Mean]{
    \includegraphics[width=0.42\textwidth,height=4cm]{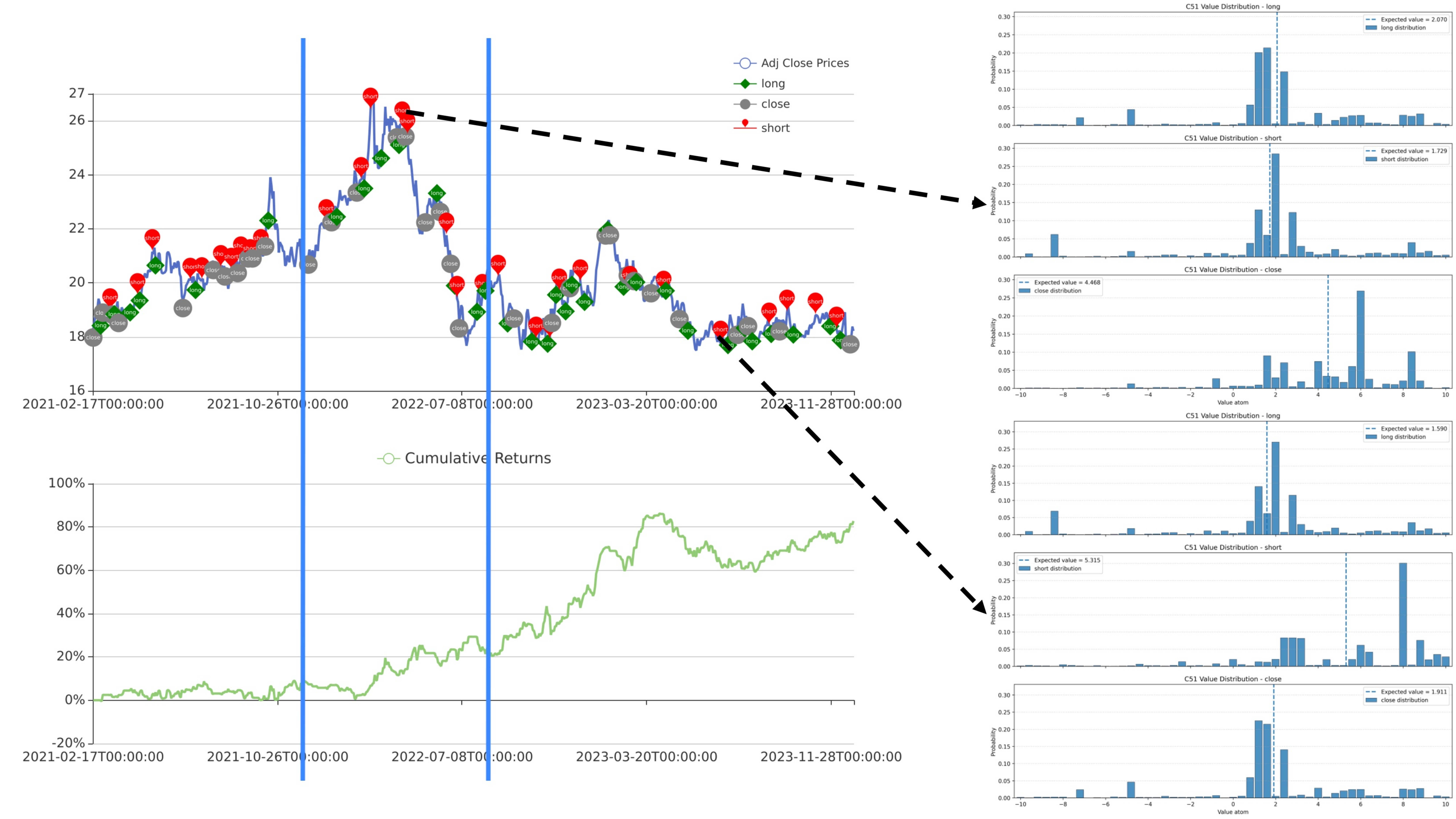}
    \label{fig:dbb_ours_mean}
}
\hspace{0.08\textwidth}
\subfloat[Ours-CVaR ($\alpha=0.1$)]{
    \includegraphics[width=0.45\textwidth,,height=4cm]{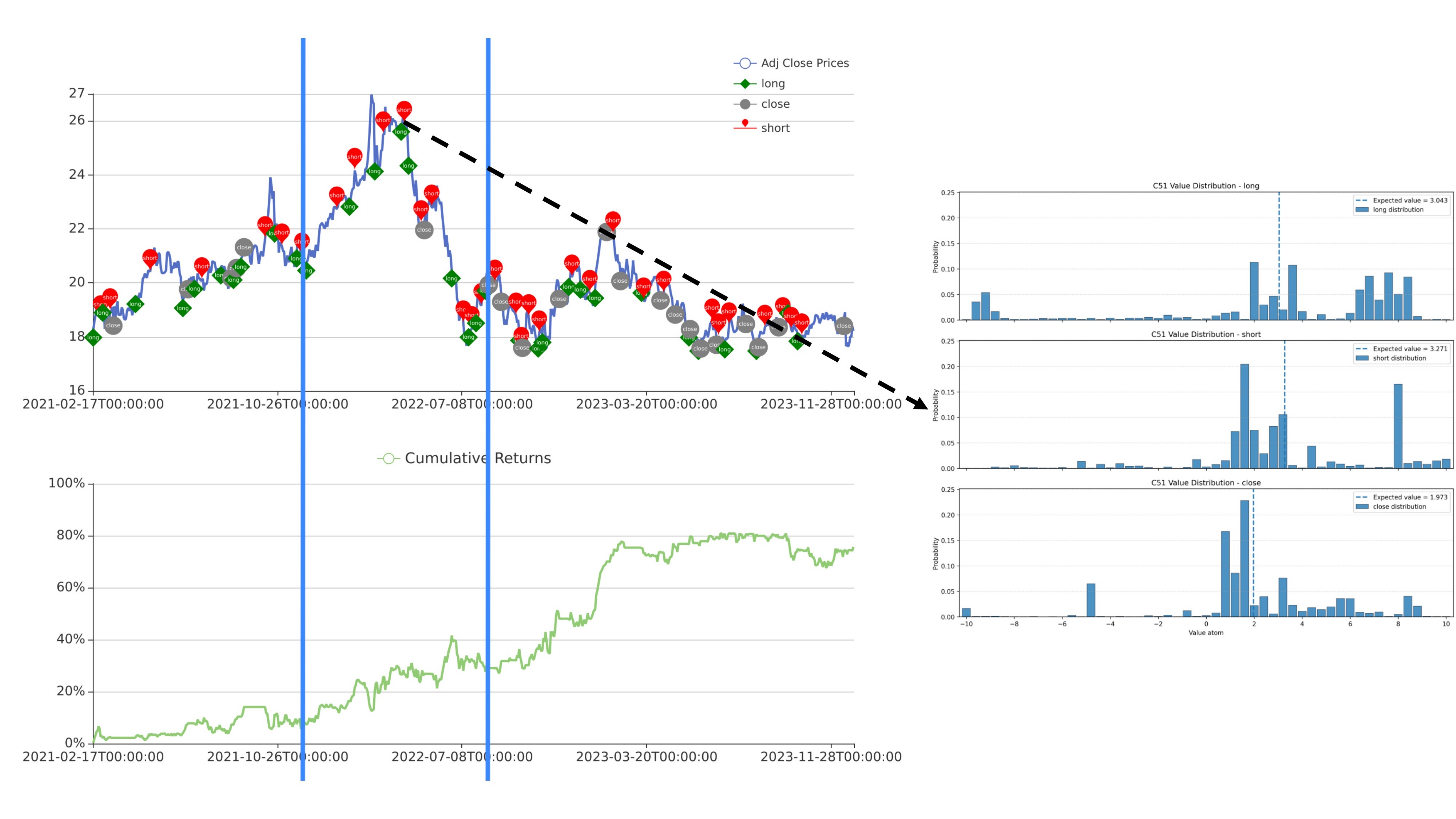}
    \label{fig:dbb_ours_cvar}
}

\caption{
Trading behavior and cumulative returns of five strategies on
\textbf{DBB} during the 2021--2024 test period.
The upper panel in each subfigure shows the adjusted close price and
trading actions, where green, gray, and red markers denote long, close,
and short actions, respectively; the lower panel shows the cumulative
return. The two blue vertical lines indicate a high-volatility stage.
For Ours-Mean and Ours-CVaR, the right panels further visualize the
action-wise return distributions estimated by the distributional critic
at representative decision states, linked to the corresponding trading
points by dashed arrows. Dashed vertical lines in the distribution
plots denote the aggregated value by each decision rules.
}
\label{fig:dbb_case_study}
\vspace{-0.1in}
\end{figure*}

We further examine how different trading policies behave under changing market conditions on \textbf{DBB}. 
As shown in Fig.~\ref{fig:dbb_case_study}, the interval between the two blue lines corresponds to a high-volatility stage, while the surrounding periods are relatively calmer. 
The upper panels show the trading actions, and the lower panels show the corresponding cumulative returns.

\textbf{DQN} captures large price movements during the high-volatility stage and rapidly accumulates returns, but its performance deteriorates noticeably when the market becomes calmer. 
\textbf{RARL} exhibits a more conservative trading pattern and avoids the pronounced post-volatility decline of DQN, but its cautious behavior also limits profit accumulation. 
\textbf{\emph{Ours-Scalar}} captures gains during the volatile stage while maintaining a more stable return trajectory as market conditions change. However, due to the scalar representation of the value function, the method failed to capture the highly volatile dynamics in market, and can make suboptimal decisions due to the inferior values learned comparing with distributional value functions.

The distributional variants exhibit distinct return--risk behaviors. 
\textbf{\emph{Ours-Mean}} accumulates returns more aggressively across both stages and achieves the highest cumulative return, consistent with its expectation-based decision rule. The representative states in Fig.~3(d) further illustrate this decision mechanism. Near the price peak, the short action has a substantially higher expected return than long and close, whereas in a later stable period, close obtains the highest expected return, leading the mean-based rule to switch its action accordingly, showing the accurate value learning of our method.

In contrast, \textbf{\emph{Ours-CVaR}} follows a more conservative trajectory, sacrificing part of the upside while reducing downside exposure, consistent with its lower-tail decision criterion and lower MDD. Fig.~3(e) provides a representative case where long and short have similar expected returns but different lower-tail distributions.
By explicitly evaluating the adverse tail, the CVaR rule distinguishes actions that appear similar under their mean values and favors the one with lower downside exposure.
These results show that applying different decision functionals to the learned return distribution produces distinct trading behaviors under the same market conditions.

\subsection{Generated Data Evaluation}
\label{sec:generated_data_evaluation}

We evaluate the generated market data from two complementary perspectives: correlation structure and financial stylized facts. 
We compare our generator with representative time-series generators, including \textbf{TimeGAN}~\cite{yoon2019time}, \textbf{RCWGAN}~\cite{he2022novel}, \textbf{GMMN}~\cite{li2015generative}, \textbf{CWGAN}~\cite{yu2019cwgan}, and \textbf{RCGAN}~\cite{esteban2017real}. 
We further evaluate different backbone architectures of our generator, including \textbf{LSTM}, \textbf{Informer}~\cite{zhou2021informer}, and \textbf{iTransformer}~\cite{liu2024itransformer}. 
All metrics measure the difference between generated and real market data, with lower values indicating better fidelity.

\textbf{Correlation Structure.}
We first evaluate whether the generated data preserve the dependence structure of the real market, using three metrics to measure the difference in pairwise correlations between generated and real data. \textbf{Feature-macro} measures differences in correlations between market and macroeconomic variables, \textbf{Inter-instrument} measure differences in correlations among instruments, \textbf{Inter-feature} measures differences in correlations among features within each instrument. 

\begin{table}[ht]
\centering
\caption{Correlation-structure differences between generated and real market data. Lower values are better.}
\label{tab:generated_correlation}
\vspace{-0.06in}
\fontsize{7.2pt}{7.8pt}\selectfont
\setlength{\tabcolsep}{1.8pt}
\renewcommand{\arraystretch}{0.95}

\begin{tabular}{@{}l
>{\centering\arraybackslash}p{0.82in}
>{\centering\arraybackslash}p{0.82in}
>{\centering\arraybackslash}p{0.82in}@{}}
\toprule
Method
& Feature-Macro
& Inter-Instrument
& Inter-Feature \\
\midrule
CWGAN
& 0.4542 & 0.3786 & 0.4732 \\
GMMN
& 0.3134 & 0.2807 & 0.3509 \\
RCGAN
& 0.4258 & 0.3533 & 0.4415 \\
TimeGAN
& 0.4643 & 0.3672 & 0.4590 \\
RCWGAN
& 0.4584 & 0.3701 & 0.4625 \\
\midrule
Ours-LSTM
& \second{0.2678} & \second{0.2590} & \best{0.3235} \\
Ours-Informer
& \best{0.2523} & 0.2712 & \second{0.3342} \\
Ours-iTransformer
& 0.2819 & \best{0.2361} & 0.3371 \\
\bottomrule
\end{tabular}

\vspace{-0.10in}
\end{table}

As shown in Table~\ref{tab:generated_correlation}, all three variants of our generator outperform the comparison methods across the three correlation metrics. 
\textbf{Ours-Informer}, \textbf{Ours-iTransformer}, and \textbf{Ours-LSTM} achieve the smallest feature--macro, inter-instrument, and inter-feature correlation differences, respectively, indicating better preservation of the dependence structure in real market data.

\textbf{Market Stylized Facts.}
We further evaluate whether the generated data reproduce key temporal characteristics of financial markets \cite{barberis2003style}. Evaluation metrics include \textbf{ReturnsACF} on the difference in the autocorrelation function of returns between real and generated data, \textbf{AbsReturnsACF} on the autocorrelation of absolute returns, a primary indicator of volatility clustering and \textbf{Leverage} quantifies the difference in the correlation between past returns and future volatility, reflecting the asymmetry often observed in financial markets.

\begin{table}[t]
\centering
\caption{Stylized-fact differences between generated and real market data. Lower values are better.}
\label{tab:generated_stylized}
\vspace{-0.06in}
\fontsize{7.2pt}{7.8pt}\selectfont
\setlength{\tabcolsep}{1.6pt}
\renewcommand{\arraystretch}{0.95}

\begin{tabular}{@{}l
>{\centering\arraybackslash}p{0.82in}
>{\centering\arraybackslash}p{0.92in}
>{\centering\arraybackslash}p{0.72in}@{}}
\toprule
Method &
ReturnsACF &
AbsReturnsACF &
Leverage \\
\midrule
CWGAN
& 0.2088 & 0.1189 & 0.2883 \\
GMMN
& 0.0825 & 0.0766 & 0.2221 \\
RCGAN
& 0.1350 & 0.1105 & 0.2983 \\
TimeGAN
& 0.2189 & 0.1320 & 0.2965 \\
RCWGAN
& 0.1840 & 0.1146 & 0.3033 \\
\midrule
Ours-LSTM
& 0.0389 & \second{0.0461} & \second{0.1725} \\
Ours-Informer
& \best{0.0327} & \best{0.0458} & 0.1937 \\
Ours-iTransformer
& \second{0.0357} & 0.0488 & \best{0.1706} \\
\bottomrule
\end{tabular}

\vspace{-0.2in}
\end{table}

Table~\ref{tab:generated_stylized} further shows that our generator better reproduces key financial stylized facts. 
\textbf{Ours-Informer} achieves the smallest differences in returns and absolute-returns autocorrelations, while \textbf{Ours-iTransformer} best preserves the leverage effect. 
Together, these results show that the proposed generator preserves both cross-variable dependence and temporal market characteristics.

\section{Conclusion}

In this paper, we study robust financial trading under hidden market regimes and uncertain future returns. We frame this as a Bayesian two-player zero-sum game, where an adversary simulate worst-case market via a GAN-based market simulator, and a trading agent maximize profit under such adversarial market. We formulate the solution as a robust Markov Perfect Bayesian Equilibrium, which we establish convergence via Bayesian fictitious self-play. To handle inherent market uncertainties, we model full market distribution via a distributional critic and prove its convergence via robust value iteration. The critic naturally supports flexible decision rules for maximizing profit and minimizing drawback. Experiments on nine ETFs shows our method achieves flexible and strong trading performance, and improved profitability in highly volatile markets such as the COVID-19 pandemic.

\bibliographystyle{IEEEtran}
\bibliography{tkde}

\appendices

\section{Theoretical Results}

\subsection{Existence of RMPBE}
\label{proofrmpbe}
The proof of the existence of RMPBE is given below:

\begin{proof}
By the consistency condition, $b_t=g(s_t)$ for the fixed belief map
$g:\mathcal S\to\Delta(\Theta)$, so the belief state $x_t=(s_t,b_t)=(s_t,g(s_t))$ is in bijection with $s_t$. The reachable belief-state space $\mathcal X=\{(s,g(s)):s\in\mathcal S\}$ is therefore finite, with $|\mathcal X|=|\mathcal S|$.

We first verify the Markov property. Given $(s_t,a_t)$ and the adversarial perturbation $M^{\mathrm{adv}}_t$, the macro factor is drawn as $M_t\sim p(\cdot\mid\theta_t)$ and the market transitions according to $p(X_{t+1}\mid X_{t-L:t},M_t+\epsilon M^{\mathrm{adv}}_t)$. By the sufficiency of $f$ and the Markov regime dynamics in Assumption~\ref{finiteassumption}, the conditional law of $(s_{t+1},r_t)$ given the full history depends on that history only through $(s_t,a_t,M^{\mathrm{adv}}_t)$. Since $b_{t+1}=g(s_{t+1})$ is a deterministic function of $s_{t+1}$, the same holds for $(s_{t+1},b_{t+1},r_t)$.
The kernel is therefore a fixed function of the current state and the two players' actions, and does not depend on either player's policy.

Because $b$ is a function of $s$, conditioning a stationary policy on $(s,b)$ is equivalent to conditioning it on $s$; in particular the adversarial policy class $\Pi_{\mathrm{adv}}=\prod_{s\in\mathcal S}\Delta(\mathcal M^{\mathrm{adv}})$ used in the original formulation coincides with the class of stationary policies on $\mathcal X$, so the reduction does not enlarge either player's strategy set.

The problem is thus a finite, fully observed, discounted zero-sum Markov game on $\mathcal X$ with action sets $\mathcal A$ and $\mathcal M^{\mathrm{adv}}$, bounded rewards, and $\gamma\in[0,1)$. Shapley's theorem gives a stationary mixed-strategy saddle point $(\pi^*,\pi^*_{\mathrm{adv}})$ satisfying, for all $x\in\mathcal X$,
\begin{equation*}
V^{\pi,\pi^*_{\mathrm{adv}}}(x)\le V^{\pi^*,\pi^*_{\mathrm{adv}}}(x)
\le V^{\pi^*,\pi_{\mathrm{adv}}}(x)
\qquad\forall\pi,\pi_{\mathrm{adv}}
\end{equation*}
The left inequality is the first condition of Definition~1 and the right inequality is the second, while $b_t=g(s_t)$ is the consistency condition by construction. Hence $(\pi^*,\pi^*_{\mathrm{adv}})$ is a RMPBE.
\end{proof}

\subsection{{Robust Value Dominance of Belief-Conditioned Policies}}
\label{proofweakdomin}

Let \(\tilde{\mathcal{B}}\subseteq\Delta(\Theta)\) be the finite belief representation used in the tabular analysis. Let \(\Pi_{\mathrm{free}}\) denote the class of trading policies that depend only on the observable state \(s\), and let \(\Pi_{\mathrm{belief}}\) denote the class of policies that depend on the belief state \((s,b)\), with \(b\in\tilde{\mathcal{B}}\). The adversarial policy class and the max--min value objective are identical for the two policy classes.

In such cases, every unconditioned policy can be viewed as a belief-conditioned policy that ignores its belief argument:
\begin{equation}
\pi(a\mid s,b)=\pi(a\mid s),
\qquad
\forall b\in\tilde{\mathcal{B}}.
\end{equation}
Consequently,
\(\Pi_{\mathrm{free}}\subseteq\Pi_{\mathrm{belief}}\). Hence, for any initial distribution \(\rho\) over \(\mathcal S\times\tilde{\mathcal B}\), optimizing the same worst-case value over the larger class gives
\begin{equation*}
J_{\mathrm{belief}}^\star(\rho)
\ge
J_{\mathrm{free}}^\star(\rho).
\end{equation*}
\qed

\subsection{Contraction of robust Bellman operator}
\label{appendix:qcontraction}

We state the contraction argument on the finite belief-state game \(\mathcal{S}\times\tilde{\mathcal{B}}\). For a fixed pair of trading and adversarial policies, let \(\mathcal{F}_{\pi, \pi_{\mathrm{adv}}}\) denote the one-step Bellman update induced by the market generator, the Bayesian belief update, and the two policies. Its continuation term is an expectation of \(Q(S',A',B')\). The robust Bellman operator \(\mathcal{B}\) in the main text is obtained by taking the corresponding pointwise maximum over trading policies and minimum over adversarial policies.

For any bounded \(Q_1,Q_2\), any policy pair, and any \((s,a,b)\),
\begin{equation}
\left|
(\mathcal{F}_{\pi,\pi_{\mathrm{adv}}}Q_1)(s,a,b)
-(\mathcal{F}_{\pi,\pi_{\mathrm{adv}}}Q_2)(s,a,b)
\right|
\leq
\gamma\lVert Q_1-Q_2\rVert_{\infty},
\end{equation}
because the one-step transition and policy terms form a probability kernel. For two finite collections of real numbers, taking a pointwise minimum or maximum cannot increase their largest pairwise difference. Applying this fact successively to the adversarial minimum and the trading maximum gives 
\begin{equation}
\lVert\mathcal{B}Q_1-\mathcal{B}Q_2\rVert_{\infty}
\leq
\gamma\lVert Q_1-Q_2\rVert_{\infty}.
\end{equation}
Thus \(\mathcal{B}\) is a \(\gamma\)-contraction. Since rewards are bounded and \(\gamma\in[0,1)\), Banach's fixed-point theorem gives a unique robust scalar value fixed point.
\qed

\subsection{Contraction of the distributional robust Bellman operator}
\label{distri_contraction}
We now establish the distributional counterpart of the previous result. Throughout this subsection the policy pair \((\pi,\pi_{\mathrm{adv}})\) is held fixed, so that \(\mathcal{B}^{D}\) acts as an evaluation operator. Under Assumption 1 rewards are bounded and \(\gamma\in[0,1)\), so every return distribution below is supported on one common bounded interval. As in the main text, distances between return distributions are measured in the supremal Cram\'er metric: for distributions \(\nu,\nu'\) with cumulative distribution functions \(F_{\nu},F_{\nu'}\),
\begin{equation}
\ell_2(\nu,\nu')
=\left(\int_{\mathbb{R}}
\big(F_{\nu}(x)-F_{\nu'}(x)\big)^{2}dx\right)^{1/2},
\end{equation}
\begin{equation}
\bar{\ell}_2(Z_1,Z_2)
=\sup_{s,a,b}\;
\ell_2\big(Z_1(s,a,b),Z_2(s,a,b)\big).
\end{equation}

Under Assumption 1, and for any fixed \((\pi,\pi_{\mathrm{adv}})\),
\begin{equation}
\bar{\ell}_2\big(\mathcal{B}^{D}Z_1,\mathcal{B}^{D}Z_2\big)
\leq
\sqrt{\gamma}\;\bar{\ell}_2(Z_1,Z_2)
\end{equation}
for all belief-conditioned return distributions \(Z_1,Z_2\). Consequently \(\mathcal{B}^{D}\) has a unique fixed point \(Z^{\pi,\pi_{\mathrm{adv}}}\), and its iterates converge to it geometrically at rate \(\sqrt{\gamma}\).

To proof this, fix \((s,a,b)\). In the definition of \(\mathcal{B}^{D}\) in the main text the sum runs over \((\theta,\tilde{M},X',M^{\mathrm{adv}},a')\), and the coefficient multiplying \(Z(s',a',b')\) is
\begin{equation}
\begin{aligned}
w=\;&p(\theta\mid s)\,p(M\mid\theta)\,\pi_{\mathrm{adv}}(M^{\mathrm{adv}}\mid s)\\
&\times p(X'\mid M+\epsilon M^{\mathrm{adv}},X)\,\pi(a'\mid s',b').
\end{aligned}
\end{equation}
These coefficients are nonnegative and sum to one over the finite index set, and they do not involve \(Z\): the successor \(s'\) is determined by \(X'\), and by Assumption 1 the successor belief \(b'\) is the deterministic Bayes update of \(b\). Writing \(Y\) for a random variable distributed as the mixture \(\sum w\,Z(s',a',b')\), the operator therefore returns the distribution of \(r+\gamma Y\). 

If \(Y\) has cumulative distribution function \(F\), then \(r+\gamma Y\) has cumulative distribution function \(x\mapsto F\big((x-r)/\gamma\big)\). Substituting \(u=(x-r)/\gamma\), so that \(dx=\gamma\,du\), in the integral defining \(\ell_2\) shows that the distance between the distributions of \(r+\gamma Y\) under two laws \(\nu,\nu'\) equals \(\sqrt{\gamma}\,\ell_2(\nu,\nu')\). The identity is exact, and it is why the modulus is \(\sqrt{\gamma}\) rather than \(\gamma\); for \(\gamma=0\) both sides vanish.

The cumulative distribution function of a mixture is the corresponding mixture of cumulative distribution functions, so applying Jensen's inequality to the convex map \(t\mapsto t^{2}\) bounds the squared distance between two mixtures with common weights by the weighted average of the squared distances between their components.

For any \(Z_1,Z_2\) and any \((s,a,b)\)
\begin{equation}
\begin{aligned}
\ell_2^{2}\big(&\mathcal{B}^{D}Z_1(s,a,b),\,\mathcal{B}^{D}Z_2(s,a,b)\big)\\
&=\gamma\,\ell_2^{2}\Big(\sum w\,Z_1(s',a',b'),\;\sum w\,Z_2(s',a',b')\Big)\\
&\leq\gamma\sum w\,
\ell_2^{2}\big(Z_1(s',a',b'),Z_2(s',a',b')\big)\\
&\leq\gamma\,\bar{\ell}_2^{2}(Z_1,Z_2),
\end{aligned}
\end{equation}
where the last step bounds each term by the supremum and uses \(\sum w=1\). Taking square roots and then the supremum over \((s,a,b)\) yields the stated contraction. Since the state, action and belief sets are finite and all return distributions share one bounded support, the underlying space is complete under \(\bar{\ell}_2\) \cite{rowland2018analysis}; as \(\sqrt{\gamma}<1\), Banach's fixed-point theorem gives the unique fixed point and the geometric rate.

Two points delimit the scope of this result. First, the policy pair must be fixed: the pointwise maximum and minimum used in the scalar proof have no counterpart here, because greedy selection acts on distributions through a scalar functional and is discontinuous, so the distributional \emph{optimality} operator is not a contraction in this metric \cite{bellemare2017distributional}. Second, the practical implementation applies the categorical projection \(\Pi_{\mathcal{C}}\) after each update; since \(\Pi_{\mathcal{C}}\) is non-expansive in \(\bar{\ell}_2\) \cite{rowland2018analysis}, the projected operator \(\Pi_{\mathcal{Z}}\mathcal{B}^{D}\) inherits the \(\sqrt{\gamma}\)-contraction, which is the starting point of the next part.
\qed

\subsection{Worst-case convergence of the categorical evaluation}
\label{appendix:c51}

We next analyze distributional \emph{policy evaluation} under the worst-case adversary. Let \(\pi(a\mid s,b)\) be fixed, let \(b\in\tilde{\mathcal{B}}\), and let \(\pi_{\mathrm{adv}}(M^{\mathrm{adv}}\mid s)\) belong to the admissible adversarial policy class \(\Pi_{\mathrm{adv}}\). Denote the induced one-step reward--transition kernel by \(\mathcal{P}^{\pi_{\mathrm{adv}}}(r,s',b'\mid s,b,a)\). Because the adversary is stationary and chooses its mixed perturbation independently at each state, \(\Pi_{\mathrm{adv}}=\prod_{s\in\mathcal{S}}\Delta(\mathcal{M})\) is rectangular, so the minimization below decomposes statewise. We further assume that the C51 support \([V_{\min},V_{\max}]\) contains every one-step transformed categorical target, so that the categorical projection preserves the first moment.

For fixed policies, define the scalar and distributional evaluation operators by
\begin{equation}
\begin{aligned}
(\mathcal{F}_{\pi,\pi_{\mathrm{adv}}}Q)&(s,a,b)
=\\
&\mathbb{E}_{\pi_{\mathrm{adv}}}
\left[
R+\gamma\sum_{a'}\pi(a'\mid S',B')Q(S',a',B')
\,\middle|\,s,a,b
\right],\\
(\mathcal{F}^{D}_{\pi,\pi_{\mathrm{adv}}}Z)&(s,a,b)
\overset{D}{=}R+\gamma Z(S',A',B'),
\end{aligned}
\end{equation}
where \((R,S',B')\sim\mathcal{P}^{\pi_{\mathrm{adv}}}(\cdot\mid s,b,a)\) and \(A'\sim\pi(\cdot\mid S',B')\). The robust scalar evaluation operator is
\begin{equation}
(\mathcal{F}^{\mathrm{rob}}_{\pi}Q)(s,a,b)
=
\min_{\pi_{\mathrm{adv}}\in\Pi_{\mathrm{adv}}}
(\mathcal{F}_{\pi,\pi_{\mathrm{adv}}}Q)(s,a,b).
\end{equation}

Formally, under the finite-game assumption and \((s,b)\)-rectangularity, fix a trading policy \(\pi\). The robust scalar operator \(\mathcal{F}^{\mathrm{rob}}_{\pi}\) is a \(\gamma\)-contraction in \(\lVert\cdot\rVert_{\infty}\) and has a unique fixed point \(Q^{\pi,\mathrm{rob}}\). Let \(\pi_{\mathrm{adv}}^{\star}\) be a stationary minimizer at that fixed point. Then \(\Pi_{\mathcal{Z}}\mathcal{F}^{D}_{\pi,\pi_{\mathrm{adv}}^{\star}}\) is a \(\sqrt{\gamma}\)-contraction in the supremal Cram\'er metric and its C51 iteration converges to a unique categorical fixed point \(Z_{\mathcal{C}}^{\pi,\mathrm{rob}}\). Moreover, 
\begin{equation}
\mathbb{E}
\left[Z_{\mathcal{C}}^{\pi,\mathrm{rob}}(s,a,b)\right]
=Q^{\pi,\mathrm{rob}}(s,a,b).
\end{equation}

To proof this, for \(Q_1,Q_2\), choose a minimizer of the robust update for \(Q_2\). Evaluating the update for \(Q_1\) at this same policy gives
\begin{equation}
(\mathcal{F}^{\mathrm{rob}}_{\pi}Q_1
-\mathcal{F}^{\mathrm{rob}}_{\pi}Q_2)(s,a,b)
\leq
\gamma\lVert Q_1-Q_2\rVert_{\infty}.
\end{equation}
Interchanging \(Q_1\) and \(Q_2\) proves the scalar contraction; by rectangularity, the statewise minimizers assemble into \(\pi_{\mathrm{adv}}^{\star}\). After fixing this adversary, the problem is categorical distributional policy evaluation. Distributional Bellman evaluation contracts the Cram\'er metric by \(\sqrt{\gamma}\), and \(\Pi_{\mathcal{C}}\) is non-expansive \cite{bellemare2017distributional,rowland2018analysis}. Hence the projected operator has a unique categorical fixed point. Finally, expectation consistency and first-moment preservation of the projection show that the mean of this fixed point is the unique fixed point of \(\mathcal{F}^{\mathrm{rob}}_{\pi}\).
\qed

This is an evaluation guarantee under a fixed trading policy and its stationary worst-case adversary. It does not assert contraction of a distributional optimality operator or convergence for arbitrary decision rules such as CVaR control.

\subsection{Consistency of tabular Bayesian fictitious self-play}
\label{proofnfsp}

We finally relate the training procedure to equilibrium learning. In the finite tabular case, Bayesian NFSP is interpreted as fictitious self-play on the zero-sum belief-state game. Let \(\pi_k\) and \(\pi_{\mathrm{adv},k}\) be best-response policies at iteration \(k\), and let \(\bar{\pi}_k\) and \(\bar{\pi}_{\mathrm{adv},k}\) be their empirical average policies:
\begin{equation}
\begin{aligned}
   \pi_{k+1}&\in\arg\max_{\pi}
V^{\pi,\bar{\pi}_{\mathrm{adv},k}}(s,b),
\\
 \pi_{\mathrm{adv},k+1}&\in\arg\min_{\pi_{\mathrm{adv}}}
V^{\bar{\pi}_k,\pi_{\mathrm{adv}}}(s,b), 
\end{aligned}
\end{equation}
and
\begin{equation}
\begin{aligned}
\bar{\pi}_{k+1}
&=\frac{k}{k+1}\bar{\pi}_k+\frac{1}{k+1}\pi_{k+1},\\
\bar{\pi}_{\mathrm{adv},k+1}
&=\frac{k}{k+1}\bar{\pi}_{\mathrm{adv},k}
+\frac{1}{k+1}\pi_{\mathrm{adv},k+1}.
\end{aligned}
\end{equation}
Define the statewise best-response gap by
\begin{equation}
\begin{aligned}
\mathrm{Gap}_k(s,b)
=&\max_{\pi}V^{\pi,\bar{\pi}_{\mathrm{adv},k}}(s,b)
-V^{\bar{\pi}_k,\bar{\pi}_{\mathrm{adv},k}}(s,b)\\
&+V^{\bar{\pi}_k,\bar{\pi}_{\mathrm{adv},k}}(s,b)
-\min_{\pi_{\mathrm{adv}}}
V^{\bar{\pi}_k,\pi_{\mathrm{adv}}}(s,b).
\end{aligned}
\end{equation}

Consider the finite Bayesian robust trading game. Suppose exact best responses are computed in the tabular game and beliefs are updated consistently. If
\begin{equation}
\lim_{k\rightarrow\infty}\sup_{s,b}\mathrm{Gap}_k(s,b)=0,
\end{equation}
then any limiting average policy pair \((\bar{\pi}^{\ast},\bar{\pi}_{\mathrm{adv}}^{\ast})\), together with the limiting belief system, forms a robust Markov perfect Bayesian equilibrium.

Uniform convergence of the best-response gap to zero means that neither player can improve its value by a unilateral deviation at any finite belief state. Thus the limiting average policies satisfy sequential rationality. Because the belief update remains consistent with the observed history and the induced transition kernel, the limiting belief system satisfies belief consistency. These two conditions are precisely the definition of a RMPBE. \qed

This proof is a tabular consistency result. It identifies the equilibrium target approximated by neural NFSP, but it does not claim global convergence of the neural function-approximation procedure.

\begin{algorithm}[!b]
\caption{Data Preparation and Generator Pretraining}
\label{alg:pretrain}
\begin{algorithmic}[1]
\renewcommand{\algorithmicrequire}{\textbf{Input:}}
\renewcommand{\algorithmicensure}{\textbf{Output:}}
\Require Historical market data $X$, macro indicators $M$
\Ensure Pretrained generator $(E, D, F, G, \Phi)$, belief network $\mathrm{QBN}_\xi$
\State Transform raw prices/volumes into feature set; impute missing entries via correlation-weighted cross-sectional averaging
\State Pretrain autoencoder $(E, D)$ with reconstruction loss $\mathcal{L}_e$
\State Pretrain forecaster $F$ with latent prediction loss $\mathcal{L}_f$
\State Pretrain generator $G$ and discriminator $\Phi$ with $\mathcal{L}_{\mathrm{adv}} + \lambda \mathcal{L}_{\mathrm{moments}}$ and $\mathcal{L}_\Phi$
\State Pretrain $\mathrm{QBN}_\xi$ with pinball loss on 5-day moving-averaged return quantiles at levels $[0.05, 0.25, 0.5, 0.75, 0.95]$
\end{algorithmic}
\end{algorithm}

\section{Overall Training Pipeline}
\label{pseudo}

\begin{algorithm}[!t]
\caption{Bayesian NFSP with Distributional Critic}
\label{alg:train}
\begin{algorithmic}[1]
\renewcommand{\algorithmicrequire}{\textbf{Input:}}
\renewcommand{\algorithmicensure}{\textbf{Output:}}
\Require Pretrained modules from Algorithm~\ref{alg:pretrain}, uncertainty budget $\epsilon$, discount $\gamma$, atoms $\{z_i\}_{i=0}^{K-1}$ on $[V_{\min}, V_{\max}]$, anticipatory rate $\eta$
\Ensure Distributional critic $Z_\theta$, belief network $\mathrm{QBN}_\xi$, average policies $\bar{\pi}$, $\bar{\pi}_{\mathrm{adv}}$
\State Initialize critic $Z_\theta$; target network $\bar{\theta} \gets \theta$
\State Initialize average policies $\bar{\pi}$, $\bar{\pi}_{\mathrm{adv}}$; replay buffer $\mathcal{D}_{\mathrm{rep}}$; reservoir buffers $\mathcal{D}_\pi$, $\mathcal{D}_{\mathrm{adv}}$
\For{episode $= 1, \dots, N_{\mathrm{ep}}$}
    \State Sample historical segment $X_{t-L}$ and macro context $M_{t,t-L}$
    \For{$t = 1, \dots, T$}
        \State Construct state $s_t \gets [f(X_t), x_t, a_{t-1}]$
        \State Infer belief $b_t \gets \mathrm{QBN}_\xi(s_t)$
        \Statex \hspace{\algorithmicindent}\hspace{\algorithmicindent} \textit{// Adversary move}
        \If{with probability $\eta$}
            \State $M_t^{\mathrm{adv}} \gets \arg\min_{M^{\mathrm{adv}}} \mathbb{E}[Z_\theta(s_t, a, b_t)]$
            \State Store $(s_t, M_t^{\mathrm{adv}})$ in $\mathcal{D}_{\mathrm{adv}}$
        \Else
            \State $M_t^{\mathrm{adv}} \sim \bar{\pi}_{\mathrm{adv}}(\cdot \mid s_t)$
        \EndIf
        \State $\widetilde{M}_t \gets M_t + \epsilon M_t^{\mathrm{adv}}$
        \State Generate $X_{t+1} \sim D\bigl(F(G(X_t, \widetilde{M}_t, N))\bigr)$
        \State Fine-tune $G$, $\Phi$ on rollout data
        \Statex \hspace{\algorithmicindent}\hspace{\algorithmicindent} \textit{// Trader move}
        \If{with probability $\eta$}
            \State $a_t \gets \arg\max_{a \in \mathcal{A}} \sum_{i} p_i(s_t, a, b_t)\, z_i$
            \State Store $(s_t, b_t, a_t)$ in $\mathcal{D}_\pi$
        \Else
            \State $a_t \sim \bar{\pi}(\cdot \mid s_t, b_t)$
        \EndIf
        \State Execute $a_t$; observe $r_t$, $s_{t+1}$
        \State Infer $b_{t+1} \gets \mathrm{QBN}_\xi(s_{t+1})$
        \State Store $(s_t, b_t, a_t, r_t, s_{t+1}, b_{t+1})$ in $\mathcal{D}_{\mathrm{rep}}$
        \Statex \hspace{\algorithmicindent}\hspace{\algorithmicindent} \textit{// Learning updates}
        \State Sample minibatch from $\mathcal{D}_{\mathrm{rep}}$
        \State Build projected target $m \gets \Pi_{\mathcal{C}} \mathcal{B}^{D} p$ using $Z_{\bar{\theta}}$
        \State Update $\theta$ by minimizing $\mathcal{L}(\theta) = -\sum_{i} m_i \log p_i(s_t, a_t, b_t)$
        \State Update $\bar{\pi}$ on $\mathcal{D}_\pi$ with $\mathcal{L}_{\mathrm{SL}}^{\pi}$
        \State Update $\bar{\pi}_{\mathrm{adv}}$ on $\mathcal{D}_{\mathrm{adv}}$ with $\mathcal{L}_{\mathrm{SL}}^{\mathrm{adv}}$
        \State Continue training $\mathrm{QBN}_\xi$ on realized returns
        \State Every $C$ steps: $\bar{\theta} \gets \theta$
    \EndFor
\EndFor
\end{algorithmic}
\end{algorithm}

This appendix summarizes the complete implementation pipeline of the proposed method. 
As shown in Algorithms~\ref{alg:pretrain}--\ref{alg:deploy}, the procedure consists of three stages: model pretraining, Bayesian robust policy learning, and flexible deployment. 
The first stage initializes the market generator and belief model from historical data; the second jointly learns the robust trader, adversary, and distributional critic; and the final stage removes the adversary and applies different decision rules to the learned return distribution.

\subsection{Pretraining}

Before robust policy learning, we initialize the market simulator and belief model from historical observations. 
The macro-conditioned generator is pretrained to reproduce market dynamics under different macroeconomic conditions, while the QBN learns the return-quantile representation used to infer the latent market regime. 
The resulting modules provide the market environment and belief representation for subsequent Bayesian robust learning.

\subsection{Bayesian Robust Policy Learning}

Algorithm~\ref{alg:train} performs robust policy learning in the adversarially perturbed market environment. 
At each step, the adversary perturbs the macroeconomic conditioning, the generator produces the corresponding stressed market transition, and the trader infers the latent market-regime belief through the QBN. 
Bayesian NFSP accumulates best-response behaviors to update the average trader and adversary policies, while the belief-conditioned distributional critic is optimized through the projected distributional robust Bellman update. 
The mean of the learned return distribution is used for best-response action selection during training, consistent with the policy-learning formulation in the main text.

\subsection{Flexible Deployment}

At deployment, the adversary and synthetic-market perturbation process are removed, and the trader operates directly on observed market data. 
The trained QBN infers the current market-regime belief, and the distributional critic estimates the action-wise return distributions. 
Different risk preferences are realized without retraining: the mean rule selects actions according to expected return, whereas the CVaR rule emphasizes lower-tail outcomes for downside-risk-aware trading.

\begin{algorithm}[t]
\caption{Deployment with Flexible Decision Rules}
\label{alg:deploy}
\begin{algorithmic}[1]
\renewcommand{\algorithmicrequire}{\textbf{Input:}}
\renewcommand{\algorithmicensure}{\textbf{Output:}}
\Require Trained $Z_\theta$ and $\mathrm{QBN}_\xi$ from Algorithm~\ref{alg:train}, tail level $\alpha$
\Statex \textit{// Adversary removed at deployment}
\For{each trading day $t$}
    \State $s_t \gets [f(X_t), x_t, a_{t-1}]$; \quad $b_t \gets \mathrm{QBN}_\xi(s_t)$
    \State Compute $\{p_i(s_t, a, b_t)\}$ for all $a \in \{\text{long}, \text{short}, \text{close}\}$
    \If{return-oriented}
        \State $a_t \gets \arg\max_{a \in \mathcal{A}} \sum_{i} p_i(s_t, a, b_t)\, z_i$
    \Else
        \State $a_t \gets \arg\max_{a \in \mathcal{A}} \sup_{\tau \in \{z_i\}} 
        \Bigl\{ \tau - \frac{1}{\alpha} 
        \sum_{i=0}^{K-1} p_i(s_t, a, b_t) (\tau - z_i)^{+} \Bigr\}$
    \EndIf
    \State Execute $a_t$
\EndFor
\end{algorithmic}
\end{algorithm}

\end{document}